%% file: main.tex
\documentclass[a4paper,fleqn]{cas-dc}

\usepackage[authoryear]{natbib}
\usepackage{graphicx}
\usepackage{amsmath}
\usepackage{amssymb}
\usepackage{lipsum}
\usepackage{booktabs}
\usepackage{multirow}
\usepackage{float}
\usepackage{orcidlink}
\usepackage[capitalize]{cleveref}
\crefname{section}{Sec.}{Secs.}
\Crefname{section}{Section}{Sections}
\Crefname{table}{Table}{Tables}
\crefname{table}{Tab.}{Tabs.}
\usepackage{subcaption} 
\usepackage{placeins}
\usepackage{amsthm}
\usepackage{wrapfig}
\usepackage{soul}
\usepackage{xurl}

\usepackage{enumitem}
\setlist{leftmargin=6.mm}

\usepackage[most]{tcolorbox}
\usepackage{xcolor}

\newtheorem{proposition}{Proposition}

\newcommand{\ms}[2]{#1{\scriptsize\,$\pm$#2}}

\definecolor{mediaBlue}{RGB}{0, 83, 156}  
\newtcolorbox{subsectionkeymessage}{
  colback=mediaBlue!5,
  colframe=mediaBlue,
  arc=1mm,
  left=2mm, right=2mm, top=1.5mm, bottom=1.5mm,
  boxrule=0.6pt,
  fontupper=\small,
  title={\textbf{\textsf{Key Takeaway}}},
  coltitle=white,
  colbacktitle=mediaBlue,
  attach boxed title to top left={xshift=2mm, yshift=-2mm},
  boxed title style={arc=0.5mm, boxrule=0pt, top=1pt, bottom=1pt}
}

\def\tsc#1{\csdef{#1}{\textsc{\lowercase{#1}}\xspace}}
\tsc{WGM}
\tsc{QE}
\begin{document}
\let\WriteBookmarks\relax

\input{00_frontmatter}

\maketitle

\renewcommand{\topfraction}{0.9}
\renewcommand{\dbltopfraction}{0.9}
\renewcommand{\bottomfraction}{0.5}
\renewcommand{\textfraction}{0.07}
\renewcommand{\floatpagefraction}{0.7}
\renewcommand{\dblfloatpagefraction}{0.7}
\setcounter{topnumber}{3}
\setcounter{dbltopnumber}{3}
\setcounter{bottomnumber}{2}
\setcounter{totalnumber}{5}
\makeatletter
\setlength{\@fptop}{0pt}
\setlength{\@dblfptop}{0pt}
\makeatother

\input{01_introduction}

\input{02_related_work}

\input{03_corruption_framework}

\input{04_feature_analysis}

\input{05_experiments}

\input{06_discussion}

\input{07_conclusion}
\input{08_backmatter}

\printcredits

\bibliographystyle{cas-model2-names}

\bibliography{cas-refs}



\newpage

%%%%%%%%%%%%%%%%%%%%%%%%%%%%%%%%%%%%%%%%
% Appendix
%%%%%%%%%%%%%%%%%%%%%%%%%%%%%%%%%%%%%%%%

\appendix
\crefalias{section}{appendix}
\crefname{appendix}{Appendix}{Appendices}
\Crefname{appendix}{Appendix}{Appendices}
\makeatletter
\def\cas@pre@section{Appendix~}
\def\@seccntformat#1{\csname cas@pre@#1\endcsname\csname the#1\endcsname\@seccntDot\hskip 0.5em}
\makeatother
\FloatBarrier
\counterwithin{equation}{section}
\counterwithin{table}{section}
\counterwithin{figure}{section}

\input{A_proofs}
\input{B_datasets}
\input{C_lambda}
\input{D_placement}

\input{E_propagation}
\input{F_drift_damage}

\input{G_certificate}

\input{H_adaptation}
\input{I_qualitative}
\FloatBarrier
\input{J_per_dataset}

\clearpage
\addtocounter{page}{-1}

\end{document}

%% file: 00_frontmatter.tex
\shorttitle{Feature-Level Robustness Analysis under Localized Corruptions in Endoscopic Imaging}

\shortauthors{Dorizza et al.}  

\title[mode=title]{Feature-Level Robustness Analysis under Localized Corruptions in Endoscopic Imaging}




\author[1]{Alberto Dorizza}[orcid=0000-0002-0800-2567]
\cormark[1]
\ead{alberto.dorizza@santannapisa.it}

\author[1]{Giulia {Marchiori Pietrosanti}}[orcid=0009-0007-3470-0426]
\ead{giulia.marchiori@santannapisa.it}

\author[1]{Giulio Rossolini}[orcid=0000-0002-6404-2627]
\ead{giulio.rossolini@santannapisa.it}

\author[1]{Alessandro Biondi}[orcid=0000-0002-6625-9336]
\ead{alessandro.biondi@santannapisa.it}

\affiliation[1]{
            organization={Department of Excellence in Robotics and AI, Sant'Anna School of Advanced Studies},
            addressline={Via Moruzzi, 1}, 
            city={Pisa},
            postcode={56124}, 
            state={Tuscany},
            country={Italy}}

\cortext[1]{Corresponding author}

\begin{abstract}
Deep learning models for endoscopic image analysis must cope with degradations such as blur, noise and uneven illumination, which often affect only part of the frame. Robustness benchmarks in medical imaging, however, mostly corrupt the whole image and report only the impact on the task metric. They cannot tell whether the damage from a local degradation depends on its extent or position, how it alters a pretrained backbone's representation, or whether the feature drift is large enough to matter for the task.
We address these questions with a spatially aware, feature-level robustness analysis. First, we propose a framework that applies synthetic corruptions within masks of controlled area and geometry and measures the feature drift inside and outside the corrupted region, without annotations. Then, to give this drift a task-level scale, we compare it with the certified feature-space radius of a linear head, within which no prediction can change, and derive worst-case bounds on the accuracy and Dice drop.
Experiments on three backbones, two tasks, four fine-tuning settings and eight endoscopic datasets show that, at equal corrupted area, scattered corruptions cause more damage than peripheral ones, and that the drift is never confined to the corrupted region. Moreover, the bound is often vacuous with a frozen backbone but becomes informative under suitable fine-tuning. These results indicate that robustness should be evaluated beyond whole-image corruptions, and that our analysis can serve as a pre-deployment tool showing for which backbones and fine-tuning strategies the bound reflects the observed behavior.
\end{abstract}

% % Use if graphical abstract is present
% \includegraphics[width=18cm]{figs/graphical_abstract.png}

% % Research highlights
% \begin{highlights}
% \item Customizable framework for localized and global corruptions in medical imaging
% \item Feature-level metrics capture corruption drift inside and outside perturbed regions
% \item Lipschitz decomposition links representation stability to downstream sensitivity
% %\item Spectral norm control reduces prediction sensitivity without accuracy loss
% %\item Validated on ResNet-34, ViT-B, and DINOv2 under clinically relevant perturbations

% \end{highlights}

%\nocite{*}

% Keywords
\begin{keywords}
Medical image robustness \sep
Localized image corruptions \sep
Feature space analysis \sep
Lipschitz analysis \sep
Certified robustness \sep
Endoscopy

\vspace{1cm} 

\end{keywords}

%% file: 01_introduction.tex
%%%%%%%%%%%%%%%%%%%%%%%%%%%%%%%%%%%%%%%%
% Introduction
%%%%%%%%%%%%%%%%%%%%%%%%%%%%%%%%%%%%%%%%
\section{Introduction}
\label{s:Intro}
Deep neural networks (DNNs) are increasingly used in medical imaging to address tasks such as diagnosis, clinical decision support, and intra-operative guidance \citep{zhou2021review, ma2024segment, ma2024u}. However, beyond strong average performance, their reliable deployment for clinical usage requires a careful understanding of how they behave under non-ideal acquisition conditions. In practice, medical images are influenced by several factors, including imaging hardware, operator expertise, acquisition disturbances, illumination conditions, and patient-specific conditions, all of which may introduce structured perturbations and artifacts \citep{jaspers2024robustness, kushol2023effects, melazzini2025ai}. This is particularly true in endoscopy, where the camera moves freely inside the body and image quality changes from frame to frame and from region to region of the same frame. As a result, {robustness} has become a central requirement for assessing the trustworthiness of medical vision systems.

A large body of work has studied model robustness under input corruptions, both in general computer vision scenarios and the medical field \citep{hendrycks2019benchmarking, di2024medmnist, jaspers2024robustness, marchiori2026benchmarking}. These studies typically apply a corruption to the whole image and report the degradation of a task-level metric, such as accuracy or segmentation error. While this paradigm has been useful for benchmarking robustness, it presents three important open questions.

\textit{First}, many degradations are spatially localized. For example, changes in defocus, noise, or illumination can affect a restricted region and leave the rest of the image intact. A benchmark based on global corruptions cannot tell whether the \emph{damage} (i.e., drop in task performance) caused by a local degradation depends on its extent or on its position, or both.

\textit{Second}, task-level metrics reveal whether performance degrades, but not how much and where the corruption alters the internal representation: whether its effect stays confined to the perturbed region, and whether this change is related to the damage on the task. This limitation is especially relevant in medical imaging, where annotations may be scarce, task spaces are heterogeneous, and model designers often start from pretrained model backbones \citep{juodelyte2023revisiting, juodelyte2024source, Imam2025ontherobustness}. 
In this context, an analysis at the feature level requires no annotation and characterizes the backbone independently of the downstream task.

\textit{Third}, moving to the feature level raises a problem of its own: a feature distance has no task-level scale. Feature-level analyses can rank corruptions by how much they move the features, but they do not say directly whether a given drift is large enough to matter for a given task. In this context, certified robustness offers a natural scale for this purpose: for a Lipschitz model, a prediction cannot change while the logit change that a perturbation can induce is too small to close the prediction margin \citep{tsuzuku2018lipschitz}.
Applying this analysis in the feature space, between the backbone representation and the output of a linear head, this condition gives an upper bound on the damage that a measured feature drift can cause. The bound, however, is worst-case, since it assumes the most harmful drift direction, so it may overstate the observed degradation. How conservative it is, and how this changes across backbones and fine-tuning strategies, can be measured, and can inform the choice of model in settings where such guarantees are of interest.

\begin{figure*}
    \centering
    \includegraphics[width=\textwidth]{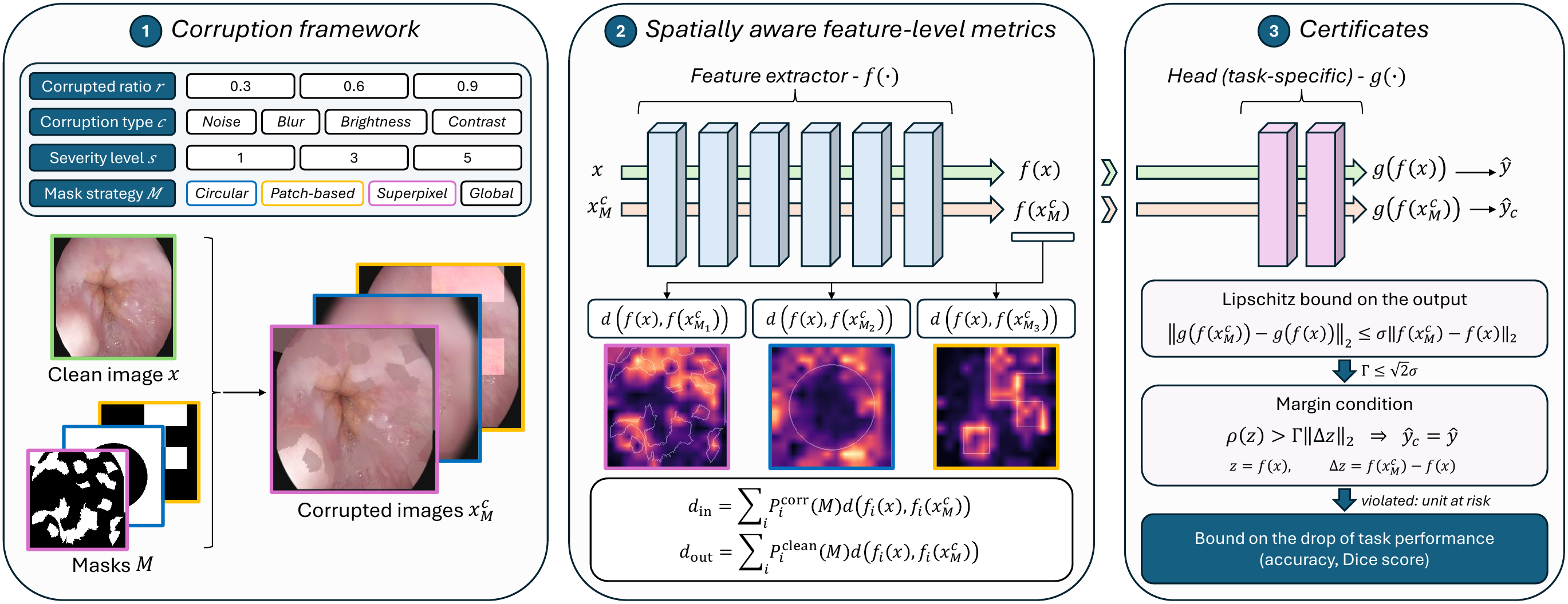}
    \caption{\small{
    Overview of the proposed analysis. (1) Corruption framework (\Cref{sec:corruption_framework}): a corruption is applied within a spatial mask, whose geometry, corrupted ratio $r$, corruption type and severity $s$ can be chosen independently. (2) Spatially aware feature-level metrics (\Cref{sec:corruption_metrics}): the clean and the corrupted image are processed by the same feature extractor, and the drift of the features is measured separately inside and outside the corrupted region. (3) Analysis of feature-level certificates (\Cref{sec:lip_analysis,sec:margin_analysis}): the Lipschitz constant of the task-specific head bounds how much the drift can change the output of the head, and comparing this change with the margin of the prediction bounds the drop of task performance.}}
    \label{fig:intro}
\end{figure*}

\textbf{This work.} We address these three limitations with a spatially aware, feature-level analysis of robustness in endoscopic imaging.
To this end, we first introduce a corruption framework, illustrated in the left block of \Cref{fig:intro}, that supports both localized and global perturbations through controllable spatial masks and corruption severities.
Building on this framework, we measure the drift between clean and corrupted features separately inside and outside the corrupted region. The two terms distinguish the direct effect of a corruption from its propagation through the backbone, and they are task-agnostic and label-free. 

We then test whether this drift is related to the damage on the downstream task, and in which region the drift that follows the damage lies.
Specifically, we decompose each model into a backbone and a linear task head, the standard protocol for probing pretrained representations, and compare the drift at the head input with the certified feature-space radius of each prediction. The samples whose drift exceeds this radius give an upper bound on the drop of accuracy (for image classification) and of the Dice score (for segmentation). We then measure, under localized corruptions of different placement, how often a corruption pushes the drift beyond the radius, how often the prediction actually changes, and how the gap between the two depends on the backbone and on the fine-tuning strategy. This analysis serves as a \emph{pre-deployment tool} and would guide the choice of backbone and fine-tuning strategy in applications where such guarantees are required but could be too conservative.

The contributions of the work are the following:
\begin{itemize}
    \item \emph{A framework for localized corruptions in endoscopy.} We apply corruptions within spatial masks whose geometry, area, corruption type and severity are controlled independently, so that corruptions of equal area but different placement can be compared;

    \item \emph{Mask-aware feature-level metrics.} We measure the feature drift separately inside and outside the corrupted region. The two terms are task-agnostic and label-free. They quantify how far a localized corruption propagates through the backbone, and indicate in which of the two regions the drift related to the task damage occurs;
    
    \item \emph{A margin-based reading of the feature drift.} We relate the drift to the certified radius of a linear head, and derive from it worst-case bounds on task metrics. Comparing these bounds with the observed degradation under localized and global corruptions shows how conservative they are for each model, and how they depend on the placement of the corruption;

    \item \emph{An extensive evaluation on endoscopic imaging.} We apply the analysis to three backbones, two tasks, four fine-tuning settings, and eight endoscopic datasets. The results show that the damage of a localized corruption strongly depends on its placement, that its effect on the features is never confined to the corrupted region, and that whether the worst-case bound is informative depends on the backbone and on the fine-tuning strategy.
\end{itemize}

The remainder of the paper is organized as follows. Section~\ref{sec:rel} reviews the related literature. Section~\ref{sec:corruption_framework} introduces the proposed framework, explaining the role of localized corruptions. Section~\ref{sec:feature_analysis} defines the mask-aware metrics used to perform a spatially aware analysis, discusses the connection between feature corruptions and their propagation to the downstream output, and derives the margin-based certificate. Section~\ref{sec:experimental_results} describes the experimental setup and reports the results. Section~\ref{sec:limitations} discusses complementary analyses and the limitations, and Section~\ref{sec:conclusion} concludes the paper. \emph{The code is publicly available}\footnote{\raggedright\url{https://github.com/albertodorizza/Feature_Level_Robustness_Analysis_under_Localized_Corruptions_in_Endoscopic-Imaging}}.

%% file: 02_related_work.tex
%%%%%%%%%%%%%%%%%%%%%%%%%%%%%%%%%%%%%%%%
% Related Work
%%%%%%%%%%%%%%%%%%%%%%%%%%%%%%%%%%%%%%%%
\section{Related Work}
\label{sec:rel}
\paragraph{Robustness Benchmarks.} The increasing adoption of deep learning in safety-critical domains has motivated extensive research on model robustness, which is essential for assessing model reliability and deployment readiness in such scenarios. Robustness can be investigated from different perspectives. One line of work focuses on \emph{adversarial perturbations}, namely input modifications optimized to fool the model, which are commonly used to assess worst-case behavior and potential malicious threats~\citep{szegedy2014intriguing, goodfellow2015explaining, madry2018towards}. Other studies address \emph{natural robustness}, which evaluates model reliability under realistic corruptions that mimic real-world acquisition conditions. One of the first notable contributions to natural robustness evaluation was ImageNet-C~\citep{hendrycks2019benchmarking}, a benchmark comprising a broad set of corruptions, ranging from classical noise patterns to weather effects and image-formatting artifacts. Several subsequent works have built on this benchmark to analyze and improve robustness under natural corruptions~\citep{bhojanapalli2021understanding, schneider2020improving, rusak2020simple}.

Natural corruptions are particularly relevant in medical imaging, where they can simulate acquisition artifacts such as sensor noise, specular reflections, and occlusions, which commonly occur in clinical practice~\citep{nazir2024recent, jimenez2025picture, rodrigues2025objective, jaspers2024robustness}. In this direction,~\citet{di2024medmnist} introduced MedMNIST-C, a direct extension of ImageNet-C to the medical domain, obtained by selecting and designing medically plausible corruptions.~\citet{zhang2022benchmarking} evaluated the robustness of deep neural networks in digital pathology, while~\citet{Boone2023ROODMRI} proposed ROOD-MRI, a framework for benchmarking robustness under out-of-distribution data, corruptions, and artifacts. More recently, frameworks such as MediMeta-C and RobustMedCLIP~\citep{Imam2025ontherobustness} have extended this analysis to medical vision-language models, evaluating their reliability under corrupted inputs.

Despite these advances, existing benchmarks share two main limitations. First, corruptions are typically applied globally to the entire image, without explicitly considering and tracing spatially localized artifacts that may affect only specific regions. Second, robustness is usually assessed through task-level metrics alone, offering limited insight into how corruptions affect internal representations and feature propagation across the model.

\paragraph{Localized Analysis of Corruptions.} Beyond simulating partial occlusions and domain-specific acquisition failures, spatially localized corruptions enable the analysis of how corrupted regions affect clean ones, and vice versa. This perspective has been previously explored in the context of adversarial patches, where worst-case perturbations are constrained to a limited spatial region~\citep{brown2017adversarial, rossolini2024attentionbased, hu2021naturalistic}. Other works have extended this view beyond adversarial settings.~\citet{gu2022vision} and~\citet{marchiori2026benchmarking} investigated robustness also under natural localized perturbations. In particular,~\citet{marchiori2026benchmarking} proposed region-aware metrics that separately quantify performance degradation inside and outside the perturbed area, with a focus on semantic segmentation models for driving scenarios. Extending this framing to the medical domain is particularly relevant for endoscopic data, where specular reflections, bubble occlusions, and instrument shadows appear as inherently localized artifacts that coexist with clean tissue regions~\citep{ali2021framework}.

\paragraph{Feature-Space Robustness.} In medical imaging, pretrained backbones are commonly adopted and fine-tuned for downstream tasks, making the robustness of their learned representations a central factor for reliable deployment  \citep{juodelyte2023revisiting, juodelyte2024source, Imam2025ontherobustness}. This makes task-agnostic robustness analysis particularly valuable for informing backbone selection and guiding the fine-tuning process. In this context, several studies have investigated model behavior through the lens of internal feature representations.~\citet{ilyas2019adversarial} and~\citet{engstrom2019adversarial} established a principled distinction between robust and non-robust features by analyzing the effect of adversarial perturbations.~\citet{raghu2021dovision} showed that Vision Transformers and CNNs develop fundamentally different internal representations, which are associated with distinct robustness properties. More recently, self-supervised methods such as DINO~\citep{caron2021emerging} and MAE~\citep{he2022masked} have been shown to learn representations that are more transferable and structurally stable than those obtained from purely supervised output-level training~\citep{ericsson2022self}. Nevertheless, the feature-level robustness of pretrained models under distribution shifts and natural corruptions, as well as its impact on downstream tasks, remains only partially understood, and its characterization is still challenging~\citep{Imam2025ontherobustness}.

\paragraph{Lipschitz Control and Certification.} The sensitivity of a network to input perturbations is commonly characterized through its Lipschitz constant~\citep{szegedy2014intriguing}, which several works constrain during training, for instance through spectral normalization~\citep{miyato2018spectral} or orthogonality constraints~\citep{cisse2017parseval}. Combining this constant with the margin of the prediction, \citet{tsuzuku2018lipschitz} certified that a prediction cannot change under any input perturbation of bounded norm. Randomized smoothing reaches the same kind of guarantee without bounding the Lipschitz constant of the network, by averaging its predictions over noisy copies of the input~\citep{cohen2019certified}. It has been extended to segmentation~\citep{fischer2021scalable}, where it has been used to certify the Dice score on medical images~\citep{laousy2023towards}, and to parametric transformations such as brightness, contrast and blur~\citep{li2021tss}. 

These certificates, however, are stated for a threat model fixed in the input space, either a norm ball or a range of parameters of a given transformation, which localized natural corruptions do not fit. We do not propose a new certificate. We apply the Lipschitz-margin condition of \citet{tsuzuku2018lipschitz} in the feature space, to a linear head for which it can be computed exactly, and use it as a reference to study how far the drift caused by a corruption is from the certified boundary.

%% file: 03_corruption_framework.tex
%%%%%%%%%%%%%%%%%%%%%%%%%%%%%%%%%%%%%%%%
% Localized Corruption Framework
%%%%%%%%%%%%%%%%%%%%%%%%%%%%%%%%%%%%%%%%
\section{Localized Corruption Framework}
\label{sec:corruption_framework}

This section introduces the proposed corruption framework, schematized in left block of \Cref{fig:intro}, for evaluating model robustness to structured input corruptions, with particular focus on spatially localized perturbations. 
Given an input image \(x \in \mathcal{X}\), where \(\mathcal{X} \subseteq \mathbb{R}^{H \times W \times C}\) denotes the input space of a dataset $\mathcal{D}$, the framework produces a corrupted version of the image together with a binary corruption mask $M \in \{0,1\}^{H \times W}$, where $M_i = 1$ indicates that pixel $i$ belongs to the corrupted region. The corrupted image $x_M^c$ is obtained by applying a corruption operator $c$ only within the selected region. The task annotation provided by downstream tasks is denoted by $y$, when available. The considered corruptions are characterized by type, spatial extent, and shape, as detailed next.

\paragraph{Corruption types.}
The framework includes perturbations from ImageNet-C~\citep{hendrycks2019benchmarking}, such as noise, blur, and color distortions, each applied at a \emph{severity level} $s$ that determines its intensity. Weather-related corruptions (snow, frost, and fog) are excluded, since they are clearly outside the scope of medical imaging. The above-mentioned corruptions are clinically relevant because they emulate many sources of image degradation routinely encountered in medical imaging workflows. 

\paragraph{Spatial extent of corruption.}
Given a mask $M$ and a corruption operator $c$, the corrupted image is defined as
\begin{equation}
    x_M^c = c(x)\odot M + x \odot (1-M),
    \label{eq:masking}
\end{equation}
where $\odot$ denotes element-wise multiplication, with the mask broadcast across channels.
In this way, the perturbation is applied only within the selected spatial support, while the remaining image content is left unchanged.
To constrain localized corruption, the size of the corrupted region is controlled through a corrupted ratio $r \in (0,1]$, defined as the proportion of corrupted pixels:
\begin{equation}
    r = \frac{\mathcal{S}}{H \cdot W}, \qquad
    \mathcal{S} = \sum_{i=1}^{H \cdot W} M_i.
\end{equation}
Accordingly, the number of non-corrupted pixels is
\(
    \bar{\mathcal{S}} = \sum_{i=1}^{H \cdot W} (1 - M_i).
\)
This parameter allows the framework to control the spatial coverage of the perturbation independently of its type and severity.

\paragraph{Shape and placement of the corruption.}
The corruption mask $M$ is automatically generated according to the selected shape, so that it matches the target corruption ratio $r$. Besides the \emph{global} mask, in which all pixels are corrupted ($M_i = 1$ for every pixel $i$) and which reproduces the standard whole-image setting, the framework supports three localized shapes, which we group into two families according to where they place the corruption.

\emph{\textbf{(i)} Encircling masks.} The corrupted region is the area outside a central circle, which stays clean. The corruption is therefore concentrated on the periphery of the frame.

\emph{\textbf{(ii)} Scattered masks.} In the \emph{patch-based} mask, the image is partitioned into regular patches, and a subset of patches is selected until the target corrupted area is reached. This serves as a simple and structured baseline for spatial corruption without semantic priors. In the \emph{superpixel-based} mask, the image is partitioned into superpixels, which are progressively selected until the desired corrupted area is obtained. This produces irregular regions that follow the content of the image, closer in shape to real localized degradations such as uneven illumination or partial occlusions. In both cases, the corrupted area is spread over the whole frame.

Since $r$ is set independently of the shape, an encircling and a scattered mask with the same $r$ corrupt the same area in different places. Comparing them separates the effect of the extent of a corruption from the effect of its placement, which a global corruption cannot do.

%% file: 04_feature_analysis.tex
%%%%%%%%%%%%%%%%%%%%%%%%%%%%%%%%%%%%%%%%
%  Feature-Level and Downstream Sensitivity
%%%%%%%%%%%%%%%%%%%%%%%%%%%%%%%%%%%%%%%%
\section{Feature-Level and Downstream Sensitivity}
\label{sec:feature_analysis}
While robustness is typically assessed through task-specific output metrics \citep{hendrycks2019benchmarking, marchiori2026benchmarking}, such measures provide limited insights into how perturbations affect the internal representations learned by the model. Thus, we focus on models decomposed into (i) a backbone, which performs feature extraction, and (ii) a head, which implements a downstream task (e.g., classification or segmentation).

The following analysis has two parts, which address the second and the third limitation discussed in \Cref{s:Intro}: \Cref{sec:corruption_metrics} defines mask-aware metrics that quantify how a localized corruption alters the representation produced by the backbone, independently of the downstream task and without annotations. \Cref{sec:lip_analysis,sec:margin_analysis} then give this feature drift a task-level scale, by comparing it with the certified radius of a linear head and by deriving from it worst-case bounds on the task metrics.

\subsection{Feature-Level Corruption Metrics}
\label{sec:corruption_metrics}

Let $f(\cdot)$ denote the feature extractor and let $I$ denote the set of spatial feature locations in the representation, each carrying a $D$-dimensional feature vector $f_i(x) \in \mathbb{R}^D$ (e.g., if the feature space has the same resolution as the input, $I = H \times W$).
The definitions below would apply to the representation produced at any depth of the backbone. Unless stated otherwise, we evaluate them on the representation that feeds the head.
For a clean input $x$ and its corrupted counterpart $x_M^c$, we measure the representation drift induced by the corruption through a generic feature-space distance $d(\cdot,\cdot)$. We first define the average feature distortion over a dataset $\mathcal{D}$ and a set of corruption operators $\mathcal{C}$ as
\begin{equation}
    A(f) = \frac{1}{|\mathcal{C}|\,|\mathcal{D}|} \sum_{c \in \mathcal{C}} \sum_{x \in \mathcal{D}} d\big(f(x), f(x_M^c)\big).
    \label{eq:features_distortion}
\end{equation}
The choice of the distance metric $d(\cdot, \cdot)$ is flexible and may depend on the representation of interest. For example, using the Mean Squared Error (MSE) over spatial feature locations and channels, we obtain
\(
    \frac{1}{|I|\,D} \sum_{i \in I} \|f_i(x) - f_i(x_M^c)\|_2^2 .
\)
A second choice, adopted in \Cref{sec:experimental_results}, is the angular distortion
\(
    \frac{1}{|I|} \sum_{i \in I}
    \left( 1 - \frac{\langle f_i(x),\, f_i(x_M^c) \rangle}{\|f_i(x)\|_2 \, \|f_i(x_M^c)\|_2} \right),
\)
which, unlike the MSE, does not depend on the norm of the features that differs across backbones and changes with fine-tuning, so its values can be compared across models. In both cases, the distance over the feature map is the average of a distance $d(f_i(x), f_i(x_M^c))$ between the feature vectors at each location.

By measuring the distance between clean and corrupted feature representations, we estimate how much the internal representation changes under corruption. Inspired by the output-level analysis performed by \citet{marchiori2026benchmarking}, we propose mask-aware metrics to assess the impact of localized corruptions on the feature space:
\begin{equation}
    A_P(f)
    =
    \frac{1}{|\mathcal{C}|\,|\mathcal{D}|}
    \sum_{c \in \mathcal{C}} \sum_{x \in \mathcal{D}}
    \sum_{i \in I}
    d(f_i(x), f_i(x_M^c)) \, P_i(M),
\end{equation}
where $P_i(M)$ is a weighting term that modulates the contribution of spatial location $i$ based on the corruption mask. 
Note that, since feature maps generally have a different spatial resolution from the input image, the input-space corruption mask is projected onto the feature grid by area averaging, so that $M_i \in [0,1]$ is the fraction of the footprint of location $i$ that is corrupted. We denote the resulting feature-level mask again by \(M\) for simplicity.

This formulation allows us to distinguish two complementary effects: the first is the distortion measured \emph{inside} the corrupted regions, obtained through
\(
    P_i^{\mathrm{corr}}(M) =
    \frac{M_i}{\sum_{j \in I} M_j},
\)
which quantifies the sensitivity of the representation in the directly affected area.
The second is the distortion measured \emph{outside} the corrupted region, obtained through
\(
    P_i^{\mathrm{clean}}(M) =
    \frac{1-M_i}{\sum_{j \in I} (1-M_j)},
\)
which captures how the corruption propagates beyond its original spatial support.

We denote the two resulting metrics by $A_{\text{in}}(f)$ and
$A_{\text{out}}(f)$, and by $A_{\text{in}}^{c}(f)$ and
$A_{\text{out}}^{c}(f)$ the same terms computed for a single
corruption $c \in \mathcal{C}$, i.e., for a given type, severity,
mask geometry and corrupted ratio. The propagation of $c$ is
measured by the ratio $A_{\text{out}}^{c}(f) / A_{\text{in}}^{c}(f)$,
and we summarize it over $\mathcal{C}$ by the leakage ratio
\begin{equation}
    R_{\text{leak}}(f) = \frac{1}{|\mathcal{C}|} \sum_{c \in \mathcal{C}}
    \frac{A_{\text{out}}^{c}(f)}{A_{\text{in}}^{c}(f)} .
    \label{eq:leak_method}
\end{equation}
A value of $0$ means that the drift is confined to the corrupted region, and a value of $1$ that the uncorrupted region is distorted as much as the corrupted one.

Both terms require only the image, the mask and the corruption, so they can be computed without annotations and before any task head is trained. Note that the outside term is not expected to vanish: the receptive field of a deep convolutional feature, or the attention of a Transformer token, generally covers pixels outside its own footprint, so a corruption can in principle reach every location. What the two terms quantify is how much of it does, and how this depends on the architecture, on the depth and on the corrupted area.

\subsection{A Task-Level Scale for the Feature Drift}
\label{sec:lip_analysis}
The metrics of \Cref{sec:corruption_metrics} measure how much the representation moves, but not whether this movement matters for a task. 
This section makes this dependence explicit.

We decompose the model as $h = g(f(x))$, where $f(\cdot)$ denotes the feature extractor and $g(\cdot)$ the downstream task-specific head, as shown in right blocks of \Cref{fig:intro}. In both tasks, the head is an affine map
\begin{equation}
    g(z) = W z + b, \qquad W \in \mathbb{R}^{K \times D},
    \label{eq:linear_head}
\end{equation}
where $K$ is the number of classes and $D$ is the feature dimension. This is the standard protocol for probing pretrained representations, and it allows all the quantities introduced below to be computed exactly. In segmentation, the head is a $1\times1$ convolution, which applies the same map independently at each location of the feature grid. Its logits are then upsampled bilinearly to the image resolution, and the predicted mask is their argmax at each pixel.

For simplicity, we denote by $z = f(x)$ the representation that feeds the head and by $\Delta z = f(x_M^c) - f(x)$ its drift under the corruption, which in this section is measured with the Euclidean norm $\|\Delta z\|_2$.

Since the head is affine, the change of the logits caused by the drift satisfies
\begin{equation}
\label{eq:lipschitz}
    \|g(z + \Delta z) - g(z)\|_2
    = \|W \Delta z\|_2
    \leq
    \sigma \, \|\Delta z\|_2 ,
\end{equation}
where the spectral norm $\sigma=\|W\|_2$ is the Lipschitz constant of the head for the Euclidean norm. This is the classical Lipschitz argument used to characterize robustness at the full-model level \citep{brau2023robust}, applied here to the head alone. Therefore, the effect of corruption at the output level can be interpreted as the result of two coupled factors: representation stability and downstream sensitivity to representation perturbations.
\Cref{eq:lipschitz}, however, bounds the change of the output logits, but it does not tell whether the prediction changes. A large change of the logits has no effect when the prediction is confident, while a small change can flip a prediction that is close to the decision boundary. What matters is therefore the \emph{margin} of the prediction.

Given a feature vector $z$, let $\hat y$ and $\tilde y$ be the classes with the largest and the second-largest logit. We then define the margin $\rho(z)$ between these two classes and the margin sensitivity $\Gamma$ of the head as
\begin{equation}
    \rho(z) = g(z)_{\hat y} - g(z)_{\tilde y}, \qquad
    \Gamma = \max_{k \neq l} \|w_k - w_l\|_2 ,
    \label{eq:gamma}
\end{equation}
where $w_k$ is the $k$-th row of $W$.
In words, the margin is the difference between the logit of the predicted class and that of the second-highest-scoring class. A feature drift $\Delta z$ can reduce this gap by at most $\Gamma\,\|\Delta z\|_2$, so the prediction cannot change as long as
\begin{equation}
    \rho(z) \;>\; \Gamma \, \|\Delta z\|_2 .
    \label{eq:safe_condition}
\end{equation}
We say that a sample, or a pixel in segmentation, is \emph{at risk} when this condition does not hold. Formal statements and proofs of these results are provided in \Cref{app:proofs}.

\paragraph{Certified radius and normalized drift.} To provide a better understanding of the previous condition,  
\Cref{eq:safe_condition} can be read as a property of the clean sample alone. For a feature vector $z$, we define the \emph{certified radius} of its prediction as
\(
    R(z) = \frac{\rho(z)}{\Gamma} .
\)
By \Cref{prop:stability} (\Cref{app:proofs}), the prediction cannot change under any drift with $\|\Delta z\|_2 < R(z)$, whatever corruption produced it. The radius depends only on the clean sample and on the head. We then express the drift caused by a corruption in units of this radius,
\begin{equation}
    \kappa(x) = \frac{\|\Delta z(x)\|_2}{R(f(x))} ,
    \label{eq:kappa}
\end{equation}
so that a sample is at risk exactly when $\kappa(x) \geq 1$. Unlike the feature distances of \Cref{sec:corruption_metrics}, the normalized drift $\kappa$ has the same meaning for every backbone and task: it measures the drift against the amount that the prediction can tolerate.

\paragraph{Scope of the analysis.}
Evaluating when a sample is at risk following the previous analysis requires both the clean and the corrupted image, which are not together available after deployment. For this reason the analysis is run before deployment, on corruptions applied to test images. On such a pair, a sample with $\kappa < 1$ is stable under every corruption that produces a drift of at most the same norm, while an at-risk sample whose prediction did not change owes its stability to the direction of this particular drift. The fraction of at-risk samples therefore describes how much of the observed robustness of a model is covered by its margins, and how much depends on the corruptions that happened to be tested, which is better discussed in the next section.

Evaluating whether a sample is at risk requires both the clean and the corrupted image. After deployment, a frame arrives already degraded and its clean version is unknown, so the two are available together only when the corruption is applied synthetically. For this reason the analysis is run before deployment, on corruptions applied to test images.

%%%%%%%%%%%%%%%%%%%%%%%%%%%%%%%%%%%%%%%%
% From Feature Drift to Task Metrics
%%%%%%%%%%%%%%%%%%%%%%%%%%%%%%%%%%%%%%%%
\subsection{From Feature Drift to Task Metrics}
\label{sec:margin_analysis}
The safe condition introduced before is stated for a single prediction. We now aggregate it over a test set, to turn a measured feature drift into worst-case bounds on the task metrics reported in our experiments, namely the accuracy for classification and the Dice score for segmentation.

\input{Table_1}

\paragraph{Bound on the accuracy.}
A prediction can change only if it is at risk. Moreover, a change reduces the accuracy only if the clean prediction was correct. Denoting by $\Delta z(x) = f(x_M^c) - f(x)$ the feature drift on image $x$ and by $\hat y(x)$ the class predicted on the clean image, the accuracy drop under corruption is therefore bounded by
\begin{equation}
\begin{split}
    \mathrm{Acc} - \mathrm{Acc}^{c} \;\leq\;
    \Pr_{x \sim \mathcal{D}} \bigl[\,
    &\hat y(x) = y \\
    \wedge\;\; &\rho(f(x)) \leq \Gamma \, \|\Delta z(x)\|_2 \,\bigr] ,
\end{split}
\label{eq:acc_bound}
\end{equation}
where $y$ is the ground-truth label.
In other words, the accuracy cannot drop by more than the fraction of images that are both correctly classified and at risk. Removing the first condition gives a bound on the fraction of changed predictions, which does not require any annotation.

\paragraph{Bound on the Dice score.}
In segmentation, the Dice score is computed on the predicted mask at the image resolution, so the safe condition must hold at each pixel of this mask, and not only at each location of the feature grid. Let $z_i \in \mathbb{R}^D$ be the feature at location $i$ of the grid. The head is applied at each location, giving the logits $g(z_i)$, which are then upsampled bilinearly to the image resolution. The logits at a pixel $p$ are therefore a weighted average $\sum_i a_i(p)\, g(z_i)$ of those of the neighboring locations, where the bilinear weights $a_i(p)$ depend only on the position of $p$, not on the input, and sum to one. Since the head is affine, this average equals the head applied to the average of the features, $g(z(p))$, with $z(p) = \sum_i a_i(p)\, z_i$. The feature $z(p)$ is never computed by the model, which upsamples the logits, but it allows the safe condition to be applied at each pixel. Since the weights do not depend on the input, the corruption moves $z(p)$ by $\Delta z(p) = \sum_i a_i(p)\, \Delta z_i$. Applying \Cref{eq:safe_condition} to $z(p)$, the prediction at $p$ cannot change as long as
\begin{equation}
    \rho(p) \;>\; \Gamma \, \|\Delta z(p)\|_2 ,
    \label{eq:safe_condition_pixel}
\end{equation}
where $\rho(p) = \rho(z(p))$ is the margin of the upsampled logits at $p$ (\Cref{app:proofs}). The condition on the grid alone would not be enough: a pixel on the lesion boundary is interpolated between a foreground and a background location, so its margin can be close to zero, and it can change label even when no location of the grid does.

Let $\Omega_{\text{risk}}$ be the set of pixels that do not satisfy \Cref{eq:safe_condition_pixel}, $\hat G$ the predicted foreground and $G$ the ground-truth foreground.
With $T = |\hat G \cap G|$ and $N = |\hat G| + |G|$, the Dice score is $\mathrm{Dice} = 2T/N$, and we denote by $\mathrm{Dice}^c$ its value after the corruption.
Only two kinds of changes can reduce it: a true positive that becomes background, and a background pixel outside the lesion that becomes foreground.
Let $n_{\mathrm{tp}} = |\Omega_{\text{risk}} \cap \hat G \cap G|$ and $n_{\mathrm{bg}} = |\Omega_{\text{risk}} \setminus (\hat G \cup G)|$ be the number of at-risk pixels of each kind.
The Dice drop under corruption is then bounded by
\begin{equation}
    \mathrm{Dice} - \mathrm{Dice}^c \;\leq\;
    \frac{2\,\bigl[\,n_{\mathrm{tp}}\,(N-T) + n_{\mathrm{bg}}\,T\,\bigr]}{N\,(N - n_{\mathrm{tp}} + n_{\mathrm{bg}})} .
    \label{eq:dice_bound} 
\end{equation}

\paragraph{Measured quantities.}
For a test set and a corruption, we report two rates over the prediction units, which are the images in classification and the pixels of the predicted mask in segmentation. The \emph{at-risk rate} is the fraction of units with $\kappa \geq 1$, and the \emph{flip rate} is the fraction of units whose prediction changes under the corruption. Since a prediction can change only if it is at risk, the flip rate never exceeds the at-risk rate (\Cref{app:proofs}), and the gap between the two measures how conservative the worst-case condition is for a given model. At the level of the task metric, we call \emph{the certified drop} on the right-hand side of \Cref{eq:acc_bound,eq:dice_bound}, and compare it with the \emph{observed drop} in accuracy and the Dice score. A certified drop close to the observed one indicates a model whose actual behavior is described by the bound, whereas a certified drop close to the clean metric indicates a bound that is too conservative to be informative.
Note that both bounds assume the worst possible direction of a drift.
They should therefore be read as upper limits on the degradation that a drift can cause.

%% file: Table_1.tex
\begin{table*}[pos=t]
\centering
\footnotesize
\setlength{\tabcolsep}{3pt}
\caption{Endoscopic datasets used in this work. \emph{Images} counts the samples kept after discarding classes with fewer than 20 images. \emph{Train}/\emph{Validation}/\emph{Test} sizes come from a stratified 70/10/20 split, redrawn for each of the five random seeds. AIRCARE is a private collection that pools four head and neck sites into a single lesion/background task.}

\label{tab:datasets}
\begin{tabular*}{\textwidth}{@{\extracolsep{\fill}}llrrrrrl@{}}
\toprule
\textbf{Dataset} & \textbf{Task} & \textbf{Images} & \textbf{Classes} & \textbf{Train} & \textbf{Validation} & \textbf{Test} & \textbf{Reference} \\
\midrule
Kvasir-v2       & Classification & 8\,000 & 8 & 5\,600 & 800 & 1\,600 & \citet{pogorelov2017kvasir} \\
Hyper-Kvasir    & Classification & 10\,636 & 20 & 7\,445 & 1\,063 & 2\,128 & \citet{borgli2020hyperkvasir} \\
Kvasir-Capsule  & Classification & 47\,216 & 12 & 33\,049 & 4\,724 & 9\,443 & \citet{smedsrud2021kvasircapsule} \\
\midrule
Kvasir-SEG      & Segmentation & 1\,000 & 2 & 700 & 99 & 201 & \citet{jha2020kvasirseg} \\
CVC-ClinicDB    & Segmentation & 612 & 2 & 429 & 60 & 123 & \citet{bernal2015wm} \\
CVC-ColonDB     & Segmentation & 380 & 2 & 266 & 39 & 75 & \citet{bernal2012towards} \\
ETIS-Larib      & Segmentation & 196 & 2 & 138 & 19 & 39 & \citet{silva2014toward} \\
AIRCARE         & Segmentation & 1\,031 & 2 & 722 & 102 & 207 & private \\
\bottomrule
\end{tabular*}
\end{table*}

%% file: 05_experiments.tex
%%%%%%%%%%%%%%%%%%%%%%%%%%%%%%%%%%%%%%%%
% Experimental Results
%%%%%%%%%%%%%%%%%%%%%%%%%%%%%%%%%%%%%%%%
\section{Experimental Part}
\label{sec:experimental_results}

The experiments follow the structure of the methodology. \Cref{sec:res_placement} uses the framework of \Cref{sec:corruption_framework} to test whether, at equal corrupted area, the damage on the task depends on where the corruption is placed. 
\Cref{sec:res_propagation} turns to the second limitation and applies the mask-aware metrics of \Cref{sec:corruption_metrics} to measure how much and where a localized corruption alters the features, and \Cref{sec:res_damage} tests whether this drift is related to the damage on the downstream task. \Cref{sec:res_guarantees} then addresses the third limitation with the margin-based analysis of \Cref{sec:lip_analysis,sec:margin_analysis}, and compares its worst-case bounds with the observed degradation.
\Cref{sec:res_qualitative} discusses qualitative results.

\subsection{Experimental Setup}
\label{sec:setup}

We instantiate the previously introduced corruption framework on two downstream tasks, three model backbones and two adaptation regimes, spanning the eight endoscopic datasets summarized in \Cref{tab:datasets}. \Cref{sec:setup_datasets} describes the datasets and the evaluation protocol, \Cref{sec:setup_models} the backbones and the fine-tuning configurations, and \Cref{sec:what_measured} the drift and damage metrics used throughout the paper.

\input{Table_2}

\subsubsection{Datasets and evaluation protocol}
\label{sec:setup_datasets}
For classification we use three public gastrointestinal datasets, Kvasir-v2 \citep{pogorelov2017kvasir}, Hyper-Kvasir \citep{borgli2020hyperkvasir} and Kvasir-Capsule \citep{smedsrud2021kvasircapsule}. The latter two are both strongly imbalanced. Classes with fewer than 20 images are dropped. The class distribution of each dataset and the removed classes are reported in \Cref{app:datasets}.
For segmentation we use four public polyp datasets, Kvasir-SEG \citep{jha2020kvasirseg}, CVC-ClinicDB \citep{bernal2015wm}, CVC-ColonDB \citep{bernal2012towards} and ETIS-Larib \citep{silva2014toward}, and one private collection, AIRCARE, acquired within the homonymous European project and covering four head and neck sites (hypopharynx, larynx, oral cavity and oropharynx) pooled into a single site-agnostic lesion/background dataset. All segmentation tasks are binary.

None of the datasets provides an official validation split. For each of them we draw a stratified 70/10/20 train/\allowbreak validation/\allowbreak test partition, as detailed in \Cref{app:datasets}, and repeat every experiment with five seeds, redrawing both the split and the head initialization each time. The validation split is used to select the best epoch and the regularization coefficient $\lambda$, whose selection rule is in \Cref{app:lambda}.

\subsubsection{Models and fine-tuning}
\label{sec:setup_models}
We consider three backbones, ResNet-34 \citep{he2016deep}, ViT-B/16 \citep{dosovitskiy2021an} and DINOv2-B \citep{oquab2024dinov}, all initialized from publicly available pretrained weights.\footnote{%
\raggedright\url{https://docs.pytorch.org/vision/main/models/generated/torchvision.models.resnet34.html};
\url{https://docs.pytorch.org/vision/main/models/generated/torchvision.models.vit_b_16.html};
\url{https://github.com/facebookresearch/dinov2}}
They cover different architectural families and representation styles, ranging from a convolutional network that strongly compresses spatial resolution towards the end of the backbone to Transformers that preserve it by design. They also differ in their pretraining paradigm, from supervised to self-supervised learning.
Since they also differ in their pretraining data, the differences between backbones reported below cannot be attributed to the architecture or to the pretraining paradigm alone.

The head is the affine map of \Cref{eq:linear_head} in both tasks, so the margin, the sensitivity $\Gamma$ and the certified radius of \Cref{sec:lip_analysis} are computed exactly, and the penalty below acts on the spectral norm $\sigma$ of the head, which bounds $\Gamma$.
We use the linear head as a probing protocol: in segmentation in particular, its clean Dice score is low for ResNet-34 with a frozen backbone (\Cref{tab:clean_metrics}).

The four configurations used throughout the paper combine two choices.
The first is \emph{how much of the network is adapted}: either the head alone (H), with the backbone frozen, or the head together with the last backbone part (H+L).\footnote{The last backbone part is \texttt{layer4} (three residual blocks) for ResNet-34, and the last four of the twelve Transformer blocks together with the final layer normalization for ViT-B/16 and DINOv2, in both tasks.} The second is \emph{whether the head is spectrally regularized} (+SN), by adding to the task loss the penalty
\begin{equation}
    \label{eq:spectral_penalty}
    \mathcal{L}_{\textit{tot}} = \mathcal{L}_{\mathrm{task}}
    + \lambda \, \|W\|_2 ,
\end{equation}
which constrains the Lipschitz constant of the downstream mapping and its margin sensitivity as well.

The coefficient $\lambda$ is selected once per task on the validation split by the rule of \Cref{app:lambda}, giving $\lambda^\star = 0.3$ for classification and $\lambda^\star = 0.1$ for segmentation. In H and H+SN the backbone is frozen, so the two configurations share the same features, and every difference between them is due to the head alone.

\begin{figure}[pos=t]
\centering
\includegraphics[width=\columnwidth]{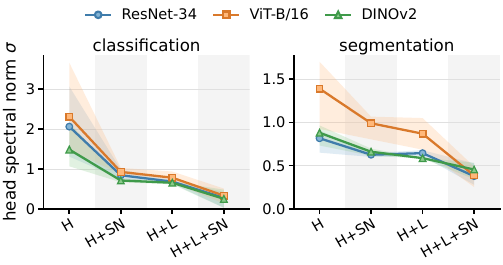}
\caption{\small{Spectral norm $\sigma$ of the head for each fine-tuning configuration, in classification (left) and segmentation (right). Each line is a backbone, averaged over the datasets of the task and five seeds. Band spans the lowest and the highest dataset. Shaded columns mark the spectrally regularized configurations, trained with the penalty weights (\Cref{app:lambda}).}}
\label{fig:head_spectral_norm}
\end{figure}

Training uses Adam with learning rate $1\times10^{-4}$ and no weight decay. Classification runs for 50 epochs with batch size 128 and a cross-entropy loss, while segmentation runs for 100 epochs with batch size 32 and a cross-entropy plus soft-Dice loss. Segmentation uses more epochs and a smaller batch because its datasets are far smaller and dense prediction holds a full feature grid per sample. The reported checkpoint is always the best epoch on validation.

The clean test metrics of all configurations are reported in \Cref{tab:clean_metrics}, and the spectral norm of the head in \Cref{fig:head_spectral_norm}. Every model is evaluated over the full factorial grid of the framework of Section~\ref{sec:corruption_framework}: four corruption types (\emph{Gaussian Noise}, \emph{Defocus Blur}, \emph{Brightness} and \emph{Contrast}), three severities ($s \in \{1,3,5\}$), three corrupted ratios ($r \in \{0.3, 0.6, 0.9\}$) and three mask geometries (\emph{circular}, \emph{patch-based} and \emph{superpixel}). The first three analyses use the corruption grid just described, while the margin-based analysis uses a contrast change applied within the two mask families, and two global corruptions in the appendix, as detailed in \Cref{sec:what_measured}. Unless stated otherwise, each figure averages over the corruption grid, the datasets of each task and the five seeds. Comparisons between two settings are paired within seed, i.e., they share the split, the head initialization and the test corrupted images. 

\subsubsection{Evaluation metrics}
\label{sec:what_measured}
In the feature space, we instantiate the mask-aware metrics of \Cref{sec:corruption_metrics} with the angular distortion of \Cref{sec:corruption_metrics}. The resulting inside and outside terms, $A_{\mathrm{in}}$ and $A_{\mathrm{out}}$, are denoted by $(1-\cos_{\mathrm{in}})$ and $(1-\cos_{\mathrm{out}})$.
Unless stated otherwise, both are measured at the representation that feeds the head. The MSE versions of the feature analyses are reported in \Cref{app:propagation,app:drift_damage}.

At the output, we report the top-1 accuracy for classification and the Dice score for segmentation. We denote by $m$ the clean metric and by $m^c$ the corrupted one.
Since clean performance varies widely across models and datasets (\Cref{tab:clean_metrics}), we also report the \emph{retained fraction} $m^c/m$, i.e., the share of its own clean performance that a model keeps under corruption, which is comparable across architectures, datasets and tasks. Its complement $1 - m^c/m$, the relative drop of the task metric, is referred to as the \emph{damage}.

For the margin-based analysis, we use the Euclidean norm $\|\Delta z\|_2$ of the drift at the head input, as required by \Cref{sec:lip_analysis}, and we report the quantities defined in \Cref{sec:margin_analysis}: the at-risk rate, the flip rate, and the certified and observed drop of the task metric. This analysis is run on a contrast change of severity~3 applied within an encircling and a scattered (superpixel) mask with $r = 0.3$, the two placements compared in \Cref{sec:res_placement}. \Cref{app:certificate_global} repeats it under two global corruptions.

\subsection{Extent and Placement of the Corruption}
\label{sec:res_placement}
\label{sec:res_geometry}

The corrupted ratio $r$ measures how much of the image is corrupted, but not where. To test whether the placement matters, we compare the two families of masks of \Cref{sec:corruption_framework} with the same corrupted area. In the \emph{encircling} geometry, the outer ring of the image is corrupted, and the center is clean. In the \emph{scattered} geometry (patch-based and superpixel masks), the same area is spread over the image and overlaps its content. Each comparison pairs two runs with the same model, dataset, seed, corruption type, severity, and corrupted ratio, so the placement is the only difference.

\begin{figure}[pos=t]
\centering
\includegraphics[width=\columnwidth]{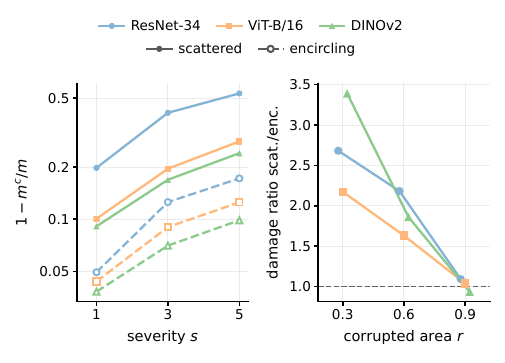}
\caption{\small{Task damage under encircling and scattered masks of equal corrupted area, in pairs of runs that differ only in the mask. Left: mean damage against severity for $r \le 0.6$ (logarithmic axis), for scattered (solid) and encircling masks (dashed). Right: median ratio of scattered to encircling damage against the corrupted area; a ratio of 1 (dashed line) means that placement does not matter, and $r = 0.9$ serves as a control. Per-task results are in \Cref{app:per_task}.}}
\label{fig:geometry}
\end{figure}

The left panel of \Cref{fig:geometry} shows the damage as a function of the severity. It is restricted to $r \le 0.6$, because at $r = 0.9$ the two masks corrupt almost the same pixels and their placement can no longer differ. At every severity and for every backbone, the scattered geometry causes more damage than the encircling one. The panel pools the two tasks by normalizing each metric by its clean value, and \Cref{app:per_task} shows them separately. The gap holds in both tasks and is larger in segmentation, where an encircling mask at the highest severity causes no more damage than a scattered mask at the lowest one, for every backbone. In classification, a scattered mask at severity 3 already matches the damage of an encircling mask at severity 5 for ResNet-34 and DINOv2, while ViT-B shows the smallest gap (\Cref{app:per_task}).

The right panel of \Cref{fig:geometry} summarizes the gap at each corrupted area. For each pair of runs, we divide the damage of the scattered mask by the damage of the encircling one, and the panel reports the median of this ratio over all pairs. A ratio of 2 means that the scattered mask causes twice the damage, and a ratio of 1 (dashed line) means that the placement does not matter. At $r = 0.3$ the ratio is between 2.2 and 3.4, depending on the backbone. At $r = 0.6$ it decreases to 1.6--2.2, as the two masks share more of their pixels. At $r = 0.9$ both masks leave only a tenth of the image clean, so they corrupt largely the same pixels. This case acts as a control. If the extra damage came from the masks themselves, for instance from their patch or superpixel structure, and not from their placement, the ratio would remain above one at $r = 0.9$. Instead, it drops to about one for every backbone.

In segmentation, part of the gap could have a simpler cause. Encircling masks leave the center of the image clean, while scattered masks fall anywhere and may therefore cover the lesion more often. To separate the two effects, we repeat the comparison on the images in which the corrupted region does not overlap the lesion, with the protocol detailed in \Cref{app:per_task}. In these images the lesion is never corrupted, so the Dice drop is caused only by the corruption of the surrounding tissue. Each geometry is evaluated on its own images without overlap, so the two sets of images are not the same. On these images, the encircling mask still causes the lower mean Dice drop for every backbone, at both $r = 0.3$ and $r = 0.6$ (\Cref{tab:geometry_none}). The placement therefore affects the damage also through the tissue around the lesion, and not only through how often the lesion itself is corrupted.

What this comparison establishes is that the corrupted ratio alone does not determine the damage. It does not separate the sensitivity of the models from the distribution of the image content: in endoscopic frames, the content of interest often lies away from the periphery, which is what an encircling mask corrupts first. In segmentation, the restriction to the images whose lesion is not corrupted controls for this. In classification, no such control is available, so the size of the effect should be read as specific to these datasets.

\begin{subsectionkeymessage}
At equal corrupted area, the damage strongly depends on where the corruption is placed: with 30\% of the image corrupted, scattered corruptions cause 2.2 to 3.4 times the damage of encircling ones. 

\end{subsectionkeymessage}

\subsection{Propagation in the Feature Space}
\label{sec:res_propagation}

\begin{figure*}[pos=t]
\centering
\includegraphics[width=0.9\textwidth]{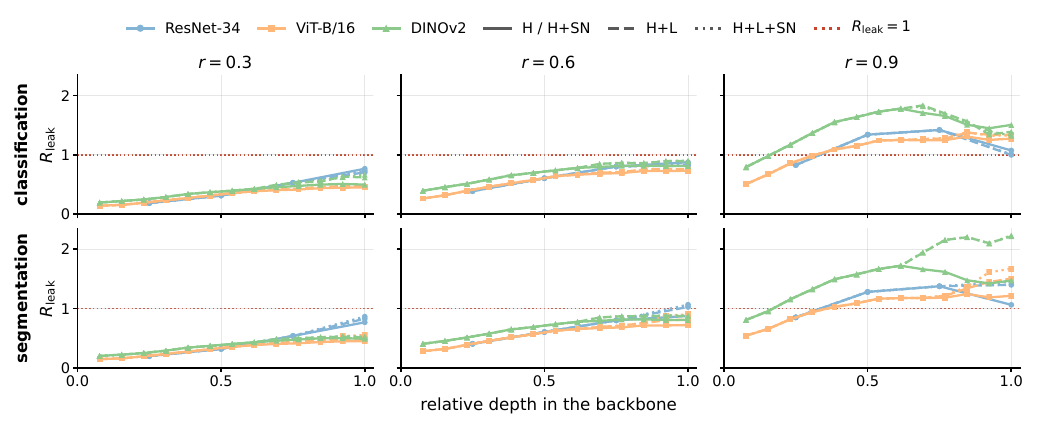}
 \caption{\small{Angular leakage ratio as a function of relative depth in the backbone. Columns correspond to the corrupted ratio $r$, rows to the task. Values are averaged over corruption types, severities, mask geometries, datasets and five seeds. 
}}
\label{fig:leakage}
\end{figure*}

Now we turn our attention to understanding whether the effect of a localized corruption stays in the corrupted region or reaches the clean one. We therefore apply the mask-aware metrics of \Cref{sec:corruption_metrics} inside and outside the corrupted region in the feature space. 

\paragraph{Propagation with depth.}
\label{sec:res_leak}
We measure propagation by the leakage ratio of \Cref{eq:leak_method}, based on the angular distortion,
\(
    R_{\mathrm{leak}} = \frac{1-\cos_{\mathrm{out}}}{1-\cos_{\mathrm{in}}} ,
    \label{eq:leakage}
\)
i.e., the drift outside the corrupted region relative to the drift inside it. 
\begin{figure*}[pos=t]
\centering
\includegraphics[width=0.9\textwidth]{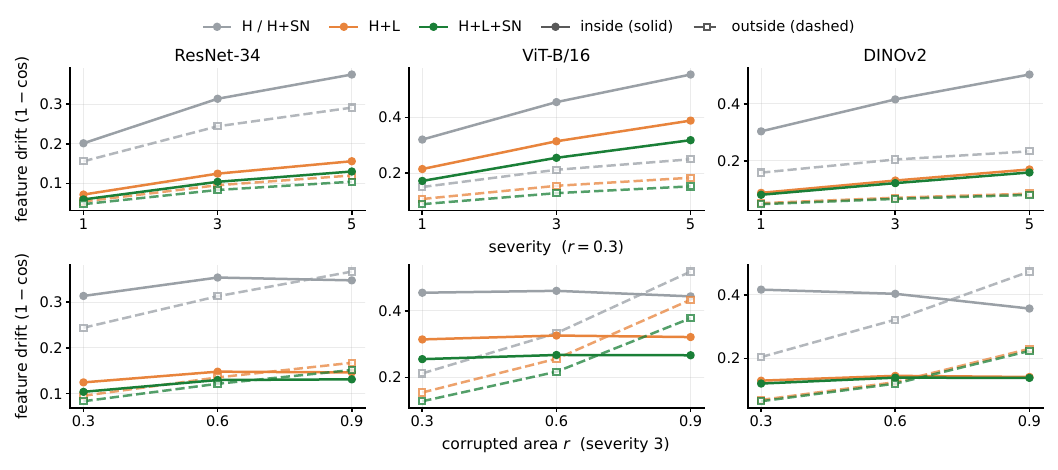}
\caption{\small{Angular distortion $(1-\cos)$ at the representation that feeds the head, inside the corrupted region (solid lines, filled circles) and outside it (dashed lines, hollow squares), for each backbone (columns). Top row: as a function of severity at fixed corrupted area ($r=0.3$). Bottom row: as a function of the corrupted area $r$ at fixed severity ($s=3$). 
}}
\label{fig:dose}
\end{figure*}
\Cref{fig:leakage} reports the leakage ratio as a function of the relative depth in the backbone. In every backbone and at every corrupted ratio, the leakage grows from the first layer to the representation that feeds the head. The way it grows depends on the architecture. In ResNet-34, the receptive field widens with depth and the spatial resolution is reduced, so each feature location mixes information from a larger part of the image \citep{luo2016understanding}. In ViT-B and DINOv2, there is no such progressive widening. Self-attention allows each token to attend to all other tokens already in the first block \citep{raghu2021dovision}. One might expect this global mixing to spread the corruption faster. Instead, in these two backbones the leakage grows more slowly and reaches lower values at the head input. At $r=0.3$, the leakage at the head input is between $0.46$ and $0.57$ for ViT-B and DINOv2, compared with $0.74$ and $0.81$ for ResNet-34.
Part of this difference may come from the resolution of the feature grid, and not only from the architecture: the final grid of ResNet-34 is $7\times7$, against $14\times14$ and $16\times16$ for the two Transformers, so a larger share of its locations has a footprint that straddles the boundary of the mask and contributes to both terms.

\paragraph{Severity and corrupted area.}
\label{sec:res_dose}

\Cref{fig:dose} shows the drift inside and outside the corrupted region as a function of the severity $s$ and of the corrupted area $r$. At fixed area ($r=0.3$), both grow with the severity, and for ResNet-34 they become more than twice as large from $s=1$ to $s=5$. At fixed severity ($s=3$), the two terms behave differently. The drift inside stays almost constant as the corrupted area grows, while the drift outside grows by up to a factor of 3.4 from $r=0.3$ to $r=0.9$. A single distance computed over the whole image would change under both parameters, without showing which one caused the change. For this reason, we report the two terms separately in the rest of the paper. \Cref{app:mse} shows that both trends also hold when the drift is measured with the MSE. The drift therefore always leaves the corrupted region. What remains open is whether this drift matters for the task.
\begin{subsectionkeymessage}
A localized corruption is never fully confined to its support in the feature space: its spread grows with the depth of the backbone and the corrupted area, and it is smaller in the two Transformers than in ResNet-34. The drift inside the support, instead, depends mainly on the severity.
\end{subsectionkeymessage}

\subsection{Feature Drift and Task Damage}
\label{sec:res_damage}
\Cref{sec:res_propagation} measured how much and where a localized corruption moves the features. This section studies how closely the drift inside and outside the corrupted region follows the damage on the downstream task.

\begin{figure*}[pos=t]
\centering
\includegraphics[width=\textwidth]{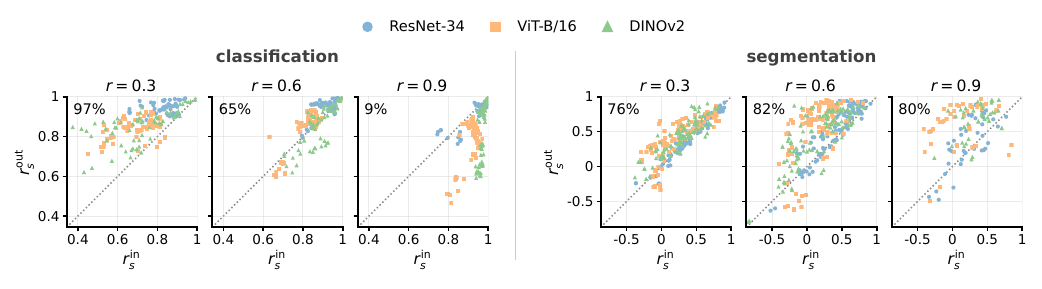}
\caption{\small
Spearman rank correlation between the task damage and the angular drift inside the corrupted region ($r_s^{\mathrm{in}}$, horizontal axis) and outside it ($r_s^{\mathrm{out}}$, vertical axis). Each point is one trained model, with the correlation computed over the corruption grid at a fixed corrupted ratio $r$. The percentage in each panel is the share of models above the diagonal, for which the outside drift is the better predictor. Left: classification, accuracy drop over all the test images. Right: segmentation, drift and Dice drop over the test images in which the corrupted region does not overlap the lesion.
}
\label{fig:predicts}
\end{figure*}

\label{sec:res_predicts}

 The test is run separately for each trained model, defined by its backbone, dataset, fine-tuning setting and seed, and for each corrupted ratio, so that only the corruption varies: its mask shape, type and severity. Each corruption is applied to every image of the test split, and both the drift and the damage are averaged over these images. Over these corruptions, we compute the Spearman rank correlation between the damage (task-metric drop, accuracy for classification, Dice for segmentation) and the inside drift ($A_{in}$), $r_s^{\text{in}}$, and between the damage and the outside drift ($A_{out}$), $r_s^{\text{out}}$. A rank correlation tests whether ordering the corruptions by drift gives the same order as ordering them by damage, so drift and damage do not need to be on the same scale. In what follows, the better predictor is the term with the higher rank correlation. \Cref{fig:predicts} plots $r_s^{\text{out}}$ against $r_s^{\text{in}}$ for every model. Points above the diagonal are models for which the outside term is the better predictor.

The left part of \Cref{fig:predicts} shows classification. At $r = 0.3$, the outside term is the better predictor for 97\% of the models, and the share is similar for each backbone. \Cref{tab:predicts_all} shows that its correlation with the accuracy drop is $0.94$ for ResNet-34 and $0.84$--$0.85$ for the two Transformers, against $0.82$ and $0.69$--$0.71$ for the inside term. The advantage shrinks as the corrupted area grows and the uncorrupted region becomes smaller. At $r = 0.6$, the outside term is better for 65\% of the models. At $r = 0.9$, where only a tenth of the image is uncorrupted, the advantage reverses, and the outside term is better for only 9\% of the models.
Note that in classification the two terms are measured on the feature grid, while the head reads a single pooled vector or class token. The correlation therefore relates the damage to the drift of the spatial representation, and not to the drift of the head input. \Cref{app:drift_damage} repeats the comparison with the MSE in place of the angular drift. The outside term remains the better predictor for ViT-B and DINOv2, while for ResNet-34 the two terms are equivalent.
At $r = 0.3$, the result holds when the severity or the mask geometry is fixed (\Cref{app:drift_damage_controls}), so it does not come only from these two factors.

The right part of \Cref{fig:predicts} shows segmentation. Here the damage also depends on whether the corruption reaches the lesion: when the lesion itself is corrupted, the Dice drop comes mostly from the corruption of the lesion pixels, and not from the propagation of the corruption. To measure the propagation, we compute both the drift and the Dice drop only on the test images in which the corrupted region does not overlap the lesion, i.e., at most 1\% of the lesion is corrupted. On these images the lesion is never corrupted, so any Dice drop comes from the corruption of the surrounding tissue. The set of such images changes with the corruption, and grid points with fewer than five images are discarded.

On these images, the outside term is the better predictor for 76--82\% of the models at every ratio. This is expected, since the lesion lies in the uncorrupted region, so its features contribute to the outside term. \Cref{tab:predicts_all} shows that the correlations are moderate, with $r_s^{\mathrm{out}}$ of $0.41$--$0.44$ against $0.24$--$0.42$ for the inside term at $r = 0.3$, because a corruption that does not touch the lesion changes the Dice score only slightly. As the overlap with the lesion grows, the better predictor moves to the inside term: the two terms are close with a partial overlap, and the inside term is the better one for most models when the lesion lies entirely inside the corrupted region (\Cref{tab:predicts_overlap}). In segmentation, the drift that follows the damage is therefore the drift of the region that contains the lesion.

\begin{figure*}[pos=t]
\centering
\includegraphics[width=0.8\textwidth]{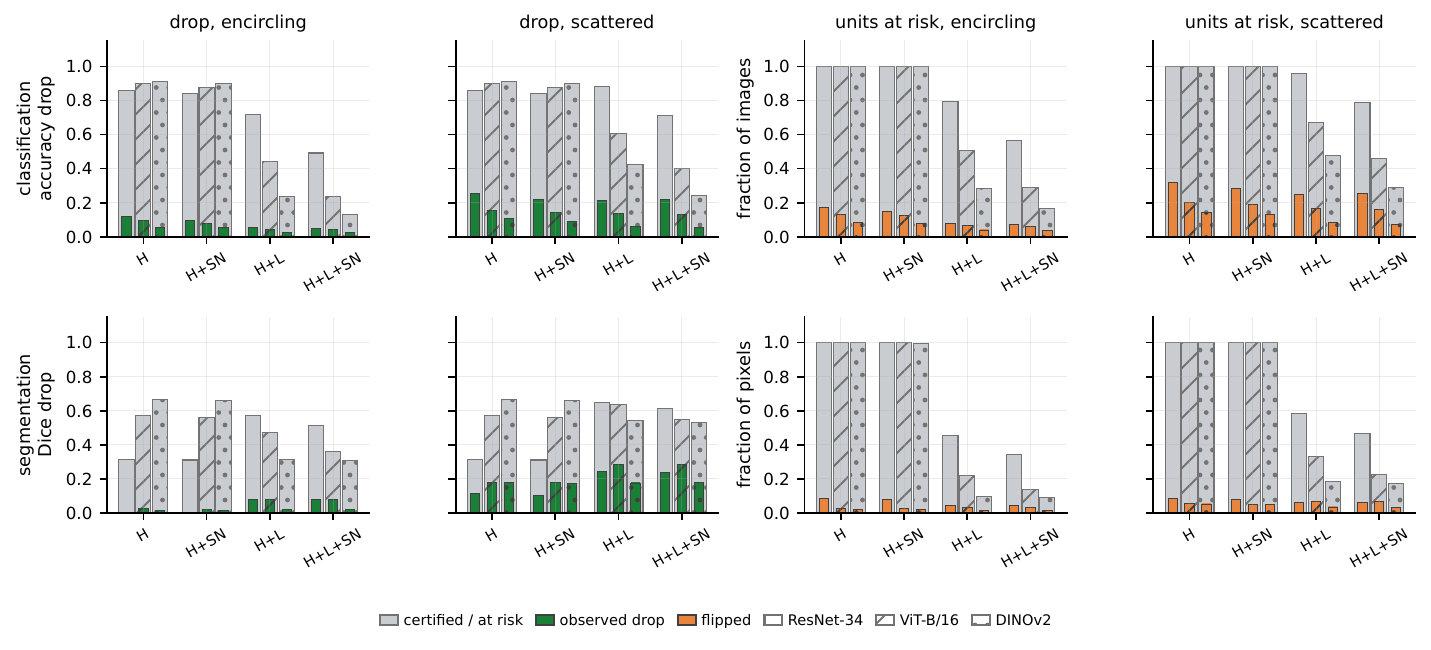}
\caption{\small{Certified and observed degradation under a contrast change of severity~3 applied within an encircling and a scattered (superpixel) mask with $r = 0.3$, in classification (top) and segmentation (bottom). Grey bars show the certified drop and at-risk rate, green bars the observed drop and orange bars the flip rate. In each group the bars are, from left to right, ResNet-34, ViT-B/16 and DINOv2. Units are images in classification and pixels of the predicted mask in segmentation.}}
\label{fig:certificate_localized}
\end{figure*}

\begin{subsectionkeymessage}
The feature drift requires no annotation, yet it orders the corruptions almost as the task damage does. In classification, the damage follows the drift outside the corrupted region when the corruption covers a minority of the image, also when the severity or the geometry is fixed. In segmentation, it follows the drift of the region that contains the lesion: outside the corrupted region when the lesion is untouched, and inside it when the lesion is corrupted. 
\end{subsectionkeymessage}

\subsection{Margin-Based Reading of the Feature Drift}
\label{sec:res_guarantees}

\Cref{sec:res_damage} shows that the drift is related to the damage, but does not determine it: the effect of a drift also depends on the margin of each prediction. 
We ask whether this bound is close to the observed drop under localized corruptions, how it depends on the placement of the corruption, and for which backbones and fine-tuning settings.

The bound is evaluated at the representation that feeds the head, with the Euclidean norm of the drift, as the certificate requires, instead of the angular distortion used in \Cref{sec:res_propagation,sec:res_damage}. The normalized drift $\kappa$ of \Cref{eq:kappa} expresses this norm in units of the certified radius, so it can be compared across backbones. In segmentation, the bound is stated on the predicted mask at the image resolution, with the safe condition of \Cref{eq:safe_condition_pixel}, so it bounds the drop of the same Dice score reported in \Cref{tab:clean_metrics}. The certificate depends only on the norm of the drift, and not on the corruption that produced it (\Cref{sec:lip_analysis}), so it applies to localized and global corruptions alike.

\Cref{fig:certificate_localized} reports the certified and observed degradation under the contrast change of severity~3 applied within an encircling and a scattered mask with $r = 0.3$.
In classification, the bound is vacuous under head-only fine-tuning: under both masks every image is at risk, and the certified drop equals the clean accuracy. With the last block fine-tuned, the certified drop falls, and adding the penalty lowers it further. With H+L+SN and the encircling mask, it is 0.13 for DINOv2, 0.24 for ViT-B and 0.49 for ResNet-34, against an observed drop of 0.02--0.05. The bound is thus informative for DINOv2, at about five times the observed drop, and looser for the other two backbones. The safe condition of \Cref{eq:safe_condition} explains this behavior. On a frozen backbone, the penalty reduces $\Gamma$, but it also reduces the margin. Fine-tuning the last block acts on the margin instead, and adding the penalty then lowers the at-risk rate for every backbone and mask, for instance from 28\% to 17\% of the images for DINOv2 under the encircling mask. 

\begin{figure*}[pos=t]
\centering
\includegraphics[width=0.7\textwidth]{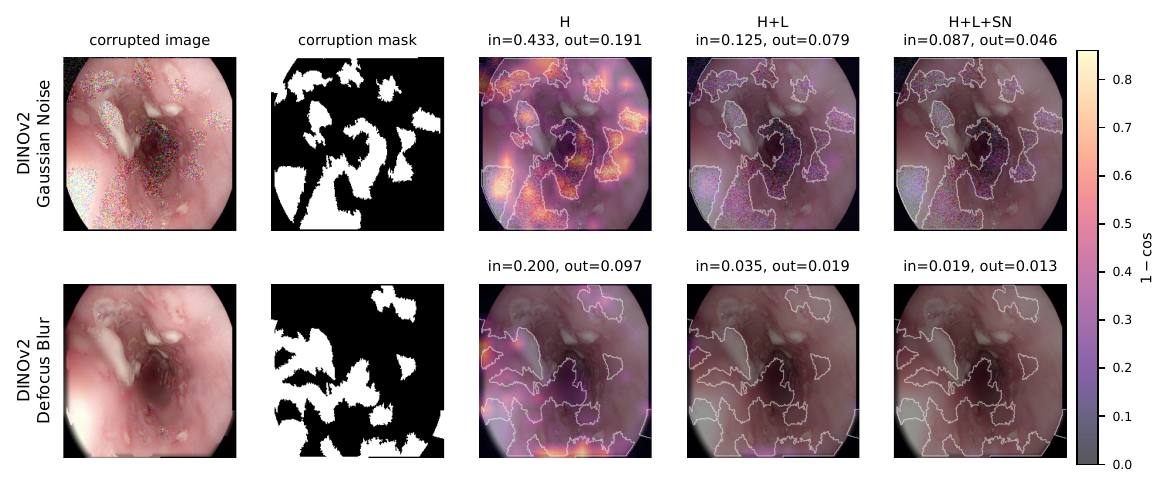}
\caption{\small{Angular distortion $1-\cos$ at the head input of DINOv2 on one Kvasir-v2 image, under Gaussian noise (top) and defocus blur (bottom) of severity 3, applied within a superpixel mask with $r=0.3$. Columns: corrupted image, corruption mask, then the distortion of each fine-tuning setting overlaid on the image, with its mean inside and outside the corrupted region. The thin contour marks the corrupted region, and the color scale is shared by all panels. H+SN is omitted because its features coincide with those of H. The same image for ViT-B and ResNet-34 is shown in \Cref{fig:qualitative_all}.}}
\label{fig:qualitative}
\end{figure*}

In segmentation, the bound of \Cref{eq:dice_bound} follows the same pattern. Under head-only fine-tuning, almost every pixel is at risk, and the certified drop is the whole clean Dice. With H+L+SN and the encircling mask, 9 to 34\% of the pixels are at risk, and the certified drop is 0.31--0.51 against an observed 0.02--0.08. The bound is looser than in classification because, in a small lesion, each pixel has a large weight in the Dice score, so a few at-risk pixels are enough to allow a large drop. It is loosest for ResNet-34, whose feature grid is the coarsest ($7\times7$, against $14\times14$ for ViT-B and $16\times16$ for DINOv2): the drift of each location reaches a larger block of pixels around the lesion.

\Cref{app:certificate_global,app:certificate_contrast} repeat the analysis under two global corruptions and shows the same pattern: the bound is vacuous with a frozen backbone and becomes informative with the last block fine-tuned. 

Finally, as shown in \Cref{fig:certificate_localized}, the scattered mask puts more units at risk than the encircling one with the last block fine-tuned, and gives a larger certified drop. The placement of a corruption therefore changes not only the damage, but also the share of predictions that the margins can protect.

\begin{subsectionkeymessage}
Under both localized and global corruptions, the worst-case bound is vacuous with a frozen backbone: every image, and almost every pixel, is at risk. Fine-tuning the last block and controlling the spectral norm of the head make it informative, most clearly for DINOv2. The placement of the corruption matters for the bound as well: a scattered corruption puts more predictions at risk than an encircling one of the same area. 
\end{subsectionkeymessage}

\subsection{Qualitative Example}
\label{sec:res_qualitative}

\Cref{fig:qualitative} shows, on a single Kvasir-v2 image, the spatial pattern behind the averages of the previous sections. It maps the angular distortion at the head input of DINOv2 under Gaussian noise and defocus blur of severity 3, applied within a superpixel mask with $r=0.3$, for each fine-tuning setting. Under head-only fine-tuning, the distortion is highest inside the corrupted region, but it is clearly visible outside it as well, on regions of the image that the corruption does not touch: the mean distortion outside the corrupted region is about half of the one inside it, both under Gaussian noise ($0.191$ against $0.433$) and under defocus blur ($0.097$ against $0.200$). Fine-tuning the last block reduces the distortion both inside and outside the corrupted region: inside it, from $0.433$ to $0.125$ under Gaussian noise and from $0.200$ to $0.035$ under defocus blur. This agrees with the averages over the classification sweep (\Cref{fig:dose_cls}), where fine-tuning the last block reduces the distortion of every backbone, and that of DINOv2 the most. For ViT-B and ResNet-34 the reduction is smaller, as shown in \Cref{app:qualitative} for the same image. The example is illustrative only: the quantitative claims rest on the averages of \Cref{sec:res_placement,sec:res_propagation,sec:res_damage,sec:res_guarantees}.

%% file: Table_2.tex
\begin{table*}[pos=t]
\centering
\footnotesize
\setlength{\tabcolsep}{3pt}
\caption{Clean test accuracy in classification and Dice score in segmentation, in percent, as mean $\pm$ standard deviation over five seeds. In H only the head is trained, with the backbone frozen, while in H+L the last backbone block is trained as well. The +SN configurations add the spectral penalty on the head, with $\lambda^\star = 0.3$ in classification and $\lambda^\star = 0.1$ in segmentation.}
\label{tab:clean_metrics}
\begin{tabular*}{\textwidth}{@{\extracolsep{\fill}}llcccccccc@{}}
\toprule
 & & \multicolumn{3}{c}{\textbf{Classification (accuracy)}} & \multicolumn{5}{c}{\textbf{Segmentation (Dice)}} \\
\cmidrule(lr){3-5} \cmidrule(lr){6-10}
\textbf{Backbone} & \textbf{Config.} & Kvasir-v2 & Hyper-Kvasir & Kvasir-Capsule & Kvasir-SEG & CVC-ClinicDB & CVC-ColonDB & ETIS-Larib & AIRCARE \\
\midrule
\multirow{4}{*}{ResNet-34}
 & H      & \ms{84.6}{0.8} & \ms{85.0}{0.4} & \ms{88.6}{0.3} & \ms{47.2}{1.8} & \ms{39.7}{4.1} & \ms{19.2}{3.1} & \ms{5.3}{2.0} & \ms{46.1}{2.8} \\
 & H+SN   & \ms{83.8}{0.6} & \ms{84.6}{0.5} & \ms{83.2}{0.4} & \ms{46.9}{1.8} & \ms{38.9}{3.6} & \ms{18.9}{2.8} & \ms{5.2}{2.1} & \ms{45.6}{2.9} \\
 & H+L    & \ms{89.6}{0.7} & \ms{88.8}{0.5} & \ms{98.8}{0.1} & \ms{72.8}{0.9} & \ms{76.9}{1.8} & \ms{65.4}{2.0} & \ms{44.0}{7.0} & \ms{75.8}{1.3} \\
 & H+L+SN & \ms{89.8}{0.8} & \ms{88.8}{0.9} & \ms{98.7}{0.1} & \ms{72.5}{0.8} & \ms{76.9}{1.8} & \ms{65.2}{2.8} & \ms{44.4}{6.7} & \ms{75.5}{1.3} \\
\midrule
\multirow{4}{*}{ViT-B/16}
 & H      & \ms{88.5}{0.7} & \ms{87.3}{0.8} & \ms{95.0}{0.2} & \ms{73.8}{0.8} & \ms{69.5}{1.8} & \ms{53.9}{2.5} & \ms{24.2}{4.6} & \ms{64.6}{1.5} \\
 & H+SN   & \ms{87.9}{0.6} & \ms{86.8}{0.7} & \ms{89.1}{0.2} & \ms{73.0}{0.7} & \ms{68.3}{1.6} & \ms{52.9}{2.8} & \ms{22.5}{4.4} & \ms{63.9}{1.5} \\
 & H+L    & \ms{91.7}{0.5} & \ms{89.5}{0.8} & \ms{99.2}{0.1} & \ms{81.6}{1.5} & \ms{87.1}{1.5} & \ms{79.6}{1.3} & \ms{66.1}{3.9} & \ms{80.3}{1.1} \\
 & H+L+SN & \ms{91.4}{0.7} & \ms{89.8}{0.6} & \ms{99.2}{0.1} & \ms{81.1}{1.5} & \ms{86.7}{1.5} & \ms{78.8}{1.2} & \ms{65.6}{4.4} & \ms{80.3}{1.1} \\
\midrule
\multirow{4}{*}{DINOv2}
 & H      & \ms{89.5}{1.0} & \ms{88.7}{0.7} & \ms{95.3}{0.1} & \ms{79.2}{1.2} & \ms{78.0}{1.9} & \ms{61.8}{3.1} & \ms{46.7}{3.5} & \ms{67.2}{1.6} \\
 & H+SN   & \ms{89.5}{0.9} & \ms{88.4}{0.8} & \ms{92.3}{0.2} & \ms{79.1}{1.0} & \ms{77.5}{1.7} & \ms{61.6}{3.1} & \ms{46.1}{3.8} & \ms{66.9}{1.5} \\
 & H+L    & \ms{93.3}{0.9} & \ms{90.9}{0.5} & \ms{99.0}{0.2} & \ms{88.4}{1.0} & \ms{90.5}{1.3} & \ms{86.6}{1.5} & \ms{78.0}{5.5} & \ms{85.6}{0.5} \\
 & H+L+SN & \ms{93.2}{0.7} & \ms{91.6}{0.4} & \ms{99.1}{0.1} & \ms{88.2}{0.9} & \ms{90.3}{1.4} & \ms{86.1}{1.9} & \ms{77.8}{4.8} & \ms{85.4}{0.8} \\
\bottomrule
\end{tabular*}
\end{table*}

%% file: 06_discussion.tex
%%%%%%%%%%%%%%%%%%%%%%%%%%%%%%%%%%%%%%%%
% Discussion and Limitations
%%%%%%%%%%%%%%%%%%%%%%%%%%%%%%%%%%%%%%%%
\section{Discussion and Limitations}
\label{sec:limitations}

The results of \Cref{sec:experimental_results} are mostly averages over the datasets of each task, and the bound is evaluated only on a few corruptions. Two further analyses complement them. \Cref{app:per_dataset} shows that the main findings hold on each dataset separately, for the effect of the placement, the relation between drift and damage and the size of the bound. \Cref{app:adaptation} reports the observed robustness of the four fine-tuning settings over the whole corruption grid. Once the last block is fine-tuned, the spectral penalty changes the retained fraction of the clean metric by less than 0.01, although it tightens the bound. A tighter bound therefore means a larger share of predictions that the margins can protect, not a smaller degradation.

These checks, however, remain within the setting of this study, which is limited to endoscopic images and to synthetic corruptions that do not reproduce structured artifacts such as specular reflections, bubbles or instruments. Each model is also trained and tested on the same dataset, and a cross-dataset evaluation is the most direct extension of this work. Some of our comparisons should be read with care. The effect of the placement depends on where the content lies in the image, and the three backbones differ in architecture, pretraining and feature resolution at the same time, so their differences cannot be attributed to a single factor. Moreover, the relation between drift and damage is measured across corruptions and averaged over the test set. It therefore ranks corruptions, but does not predict the errors on individual images.

The margin-based analysis has its own constraints. The bounds hold for an affine head and, in segmentation, for a linear upsampling of the logits, while non-linear decoders would require an estimate of the Lipschitz constant. Since both the clean and the corrupted image are needed, the analysis is meant to support model selection before deployment and does not provide a guarantee on new frames. Finally, the bounds are worst-case with respect to the direction of the drift, and should be read as upper limits on the degradation and not as predictions of it.

%% file: 07_conclusion.tex
%%%%%%%%%%%%%%%%%%%%%%%%%%%%%%%%%%%%%%%%
% Conclusion
%%%%%%%%%%%%%%%%%%%%%%%%%%%%%%%%%%%%%%%%
\section{Conclusion}
\label{sec:conclusion}

We presented a spatially aware, feature-level analysis of robustness to localized corruptions in endoscopic imaging. Across three backbones, two tasks and eight endoscopic datasets, three results emerged. First, at equal corrupted area, the damage on the task depends strongly on where the corruption is placed, so the extent of a corruption alone does not describe it. Second, the feature drift is never confined to the corrupted region. It grows with the depth of the backbone and with the corrupted area, and it grows less in the two Transformers than in ResNet-34. This drift needs no annotation, but it ranks the corruptions almost as the task damage does. Third, the worst-case bound derived from the margin of a linear head is vacuous with a frozen backbone. It becomes informative only when the last block is fine-tuned and the spectral norm of the head is controlled, and this is clearest for DINOv2. The analysis is therefore a pre-deployment tool that examines robustness beyond the final task metric, and it helps to choose the backbone and the fine-tuning strategy when a worst-case bound on the degradation is required. Future work can include several extensions. The most direct one is a cross-dataset evaluation, on data from other institutions. The analysis could also cover naturally occurring artifacts, such as specular reflections, bubbles and instruments, and other imaging modalities. Finally, the margin-based analysis can be applied to non-linear decoders, and not only to affine heads.

%% file: 08_backmatter.tex
%%%%%%%%%%%%%%%%%%%%%%%%%%%%%%%%%%%%%%%%
% Acknowledgments
%%%%%%%%%%%%%%%%%%%%%%%%%%%%%%%%%%%%%%%%

\section*{CRediT authorship contribution statement}
\textbf{Alberto Dorizza:} Conceptualization, Methodology, Software, Validation, Formal analysis, Investigation, Data curation, Visualization, Writing -- original draft, Writing -- review and editing.
\textbf{Giulia Marchiori Pietrosanti:} Conceptualization, Methodology, Software, Writing -- review and editing.
\textbf{Giulio Rossolini:} Conceptualization, Methodology, Software, Supervision, Writing -- review and editing.
\textbf{Alessandro Biondi:} Resources, Project administration, Funding acquisition, Supervision, Writing -- review and editing.

\section*{Declaration of generative AI and AI-assisted technologies in the manuscript preparation process}
During the preparation of this work the authors used ChatGPT 5 and Claude to assist with grammar correction and language refinement. After using these tools, the authors reviewed and edited the content as needed and take full responsibility for the content of the published article.

\section*{Data availability}
The seven public datasets used in this study (Kvasir-v2, Hyper-Kvasir, Kvasir-Capsule, Kvasir-SEG, CVC-ClinicDB, CVC-ColonDB and ETIS-Larib) are available from the sources cited in Table~\ref{tab:datasets}. The AIRCARE dataset is not publicly available because it contains patient images collected within the AIRCARE project. The code, the data splits and the scripts to reproduce the experiments are available at \url{https://github.com/albertodorizza/Feature_Level_Robustness_Analysis_under_Localized_Corruptions_in_Endoscopic-Imaging}.

\section*{Declaration of Competing Interest}
The authors declare that they have no known competing financial interests or personal relationships that could have appeared to influence the work reported in this paper.

\section*{Acknowledgments}
\begin{sloppypar}
This work was supported in part by the AIRCARE project (AI-Augmented Robotics For CAncer Point of CaRE), funded by the EU under the Horizon Europe programme. The funder had no role in the study design, data analysis, writing or decision to submit.
\end{sloppypar}

%% file: A_proofs.tex
\clearpage
\section{Proofs of the margin bounds}
\label{app:proofs}

This appendix proves the results of \Cref{sec:lip_analysis,sec:margin_analysis}. \Cref{app:proofs_stability} derives the safe condition of \cref{eq:safe_condition} and relates $\Gamma$ to the spectral norm of the head. \Cref{app:proofs_cls} gives the bounds on the flip rate and on the accuracy (\cref{eq:acc_bound}), and \Cref{app:proofs_seg} the safe condition at the pixels of the mask (\cref{eq:safe_condition_pixel}) and the bound on the Dice score (\cref{eq:dice_bound}). Throughout, the head is the affine map $g(z) = Wz + b$ of \cref{eq:linear_head}, whose $k$-th row is $w_k^{\!\top}$. The margin $\rho(z)$ and the margin sensitivity $\Gamma$ are defined in \cref{eq:gamma}, and $\hat y$ and $\tilde y$ are the classes with the largest and the second-largest logit.

\subsection{Safe condition and spectral norm}
\label{app:proofs_stability}

A feature perturbation $\Delta z$ changes the logit of every class $k$ by $g(z+\Delta z)_k - g(z)_k = w_k^{\!\top}\Delta z$, since the bias cancels. Therefore, the gap between two classes $k$ and $l$ changes by $(w_k - w_l)^{\!\top}\Delta z$, independently of $z$. By the Cauchy--Schwarz inequality and the definition of $\Gamma$ in \cref{eq:gamma},
\begin{equation}
    \bigl| (w_k - w_l)^{\!\top} \Delta z \bigr|
    \;\leq\; \| w_k - w_l \|_2 \, \|\Delta z\|_2
    \;\leq\; \Gamma \, \|\Delta z\|_2 .
    \label{eq:margin_bound}
\end{equation}

\begin{proposition}[Prediction stability]
\label{prop:stability}
If $\rho(z) > \Gamma\,\|\Delta z\|_2$, then $\arg\max_k g(z + \Delta z)_k = \arg\max_k g(z)_k$.
\end{proposition}

\begin{proof}
We show that the gap between the predicted class $\hat y$ and every other class $l$ remains positive after the perturbation. Before the perturbation, this gap is $g(z)_{\hat y} - g(z)_l \geq \rho(z)$, with equality when $l$ is the runner-up class $\tilde y$. After the perturbation, by \cref{eq:margin_bound},
\begin{equation*}
    g(z)_{\hat y} - g(z)_l + (w_{\hat y} - w_l)^{\!\top} \Delta z
    \;\geq\; \rho(z) - \Gamma \|\Delta z\|_2 \;>\; 0 .
\end{equation*}
This lower bound is the same for every $l$, so class $\hat y$ still has the largest logit.
\end{proof}

\paragraph{Relation with the spectral norm.}
Let $e_k$ be the $k$-th standard basis vector. For $k \neq l$, $w_k - w_l = W^{\!\top}(e_k - e_l)$ with $\|e_k - e_l\|_2 = \sqrt{2}$. Since $\|W^{\!\top}\|_2 = \|W\|_2 = \sigma$, as $W$ and $W^{\!\top}$ have the same singular values, $\|W^{\!\top} v\|_2 \leq \sigma\,\|v\|_2$ for every $v$, and we obtain $\|w_k - w_l\|_2 \leq \sqrt{2}\,\sigma$ for every pair, and therefore $ \Gamma \;\leq\; \sqrt{2}\, \sigma $. This has two consequences. First, $\Gamma$ can replace $\sqrt{2}\,\sigma$ in every bound: it is computed exactly from the rows of $W$ and is never larger, so the bound can only become tighter. Second, reducing $\sigma$ also reduces $\Gamma$, which motivates the penalty of \cref{eq:spectral_penalty}. The two constants, however, measure different things: $\sigma$ bounds how far the logit vector can move (\cref{eq:lipschitz}), while $\Gamma$ bounds how much the gap between two logits can shrink, which is what decides whether a prediction changes.

\subsection{Classification: flip rate and accuracy}
\label{app:proofs_cls}
In classification, each image gives a single prediction, so \Cref{prop:stability} applies once per image, with $z = f(x)$ the vector that feeds the head (the average-pooled feature map for ResNet-34 and the CLS token for ViT-B and DINOv2) and $\Delta z(x)$ its drift.
Let $\Pr_{x \sim \mathcal{D}}[\,\cdot\,]$ denote the fraction of images in $\mathcal{D}$ that satisfy a given condition, and let $\mathrm{FlipRate}$ be the fraction of images whose prediction changes under corruption. By \Cref{prop:stability}, such an image does not satisfy the safe condition. Therefore,
\begin{equation}
    \mathrm{FlipRate}
    \;\leq\;
    \Pr_{x \sim \mathcal{D}}
    \bigl[\, \rho(f(x)) \leq \Gamma \, \|\Delta z(x)\|_2 \,\bigr] ,
    \label{eq:flip_bound}
\end{equation}
where the right-hand side is the at-risk rate, i.e., the fraction of images with $\kappa(x) \geq 1$ (\cref{eq:kappa}). It does not require any annotation.
To bound the accuracy drop, note that the accuracy can decrease only when a correctly classified image changes its prediction, while a misclassified image that changes its prediction cannot lower it. Restricting the right-hand side to the images with $\hat y(x) = y$ gives \Cref{eq:acc_bound}.

\subsection{Segmentation: safe condition at full resolution and Dice score}
\label{app:proofs_seg}

In segmentation, the $1\times1$ convolutional head applies $g$ at each location $i$ of the feature grid, so \Cref{prop:stability} holds at each location, with feature $z_i$ and drift $\Delta z_i$. The logits are then upsampled bilinearly to the image resolution, and the Dice score is computed on the resulting mask. Checking the safe condition at the locations of the grid is not enough to bound this score. At the lesion boundary, a pixel is interpolated from foreground and background locations, whose gaps have opposite signs and partly cancel, so its margin can be much smaller than theirs. Such a pixel can change label even when all the locations it is interpolated from are safe. The next proposition states the safe condition directly at the pixels of the mask.

\begin{proposition}[Safe condition at full resolution]
\label{prop:pixel}
Let the logits at pixel $p$ be $\sum_i a_i(p)\, g(z_i)$, where the weights $a_i(p)$ do not depend on the input and sum to one, and let $\rho(p)$ be their margin. Let $z(p) = \sum_i a_i(p)\, z_i$ and $\Delta z(p) = \sum_i a_i(p)\,\Delta z_i$. If $\rho(p) > \Gamma\,\|\Delta z(p)\|_2$, the class predicted at $p$ does not change under the corruption.
\end{proposition}

\begin{proof}
Since the weights sum to one, $\sum_i a_i(p)\,(W z_i + b) = W z(p) + b$: the logits at $p$ are those of the head applied to $z(p)$, so $\rho(p) = \rho(z(p))$. Since the weights do not depend on the input, the same holds for the corrupted image, and the corruption moves $z(p)$ by $\Delta z(p)$. \Cref{prop:stability} applied to $z(p)$ and $\Delta z(p)$ gives the result. The proof does not use the sign of the weights, so it holds for any linear upsampling whose weights sum to one.
\end{proof}

By \Cref{prop:pixel}, a pixel can change label only if it belongs to the at-risk set $\Omega_{\text{risk}} = \{\, p : \rho(p) \leq \Gamma\,\|\Delta z(p)\|_2 \,\}$. To bound the Dice score, we use the notation of \Cref{sec:margin_analysis}: $\hat G$ and $G$ are the predicted and the ground-truth foreground at the image resolution, $T = |\hat G \cap G|$ and $N = |\hat G| + |G|$, so that $\mathrm{Dice} = 2T/N$, and $n_{\mathrm{tp}} = |\Omega_{\text{risk}} \cap \hat G \cap G|$ and $n_{\mathrm{bg}} = |\Omega_{\text{risk}} \setminus (\hat G \cup G)|$ count the at-risk true positives and the at-risk background pixels outside the lesion. The next proposition bounds the Dice score after the corruption in terms of these counts.

\begin{proposition}[Worst-case Dice]
\label{prop:dice}
In binary segmentation with $|G| > 0$, the Dice score after the corruption satisfies
\begin{equation}
    \mathrm{Dice}^c \;\geq\; \frac{2\,(T - n_{\mathrm{tp}})}{N - n_{\mathrm{tp}} + n_{\mathrm{bg}}} ,
    \label{eq:dice_lower}
\end{equation}
and therefore \Cref{eq:dice_bound} holds. 
\end{proposition}

\begin{proof}
By \Cref{prop:pixel}, only the pixels in $\Omega_{\text{risk}}$ can change label. A pixel that changes label falls into one of four cases. Let $n_1$ be the number of true positives that become background, $n_2$ the number of background pixels outside $G$ that become foreground, $n_3$ the number of false positives that become background, and $n_4$ the number of false negatives that become foreground. Since all of them lie in $\Omega_{\text{risk}}$, $n_1 \le n_{\mathrm{tp}}$ and $n_2 \le n_{\mathrm{bg}}$. After the corruption, $T^c = T - n_1 + n_4$, $N^c = N - n_1 + n_2 - n_3 + n_4$ and $\mathrm{Dice}^c = 2T^c/N^c$. All the denominators below are positive, since $N^c = |\hat G^c| + |G| \ge |G| > 0$.

\emph{Step 1: changes that cannot lower the Dice.}
The count $n_3$ appears only in the denominator, with a minus sign, so setting $n_3 = 0$ gives a lower bound: $\mathrm{Dice}^c \;\ge\; \frac{2\,(T - n_1 + n_4)}{N - n_1 + n_2 + n_4}$. Since $n_1 \le T$ and $T \le N$, the numerator $2(T - n_1)$ is non-negative and not larger than $2(N - n_1 + n_2)$. Adding the same $n_4 \ge 0$ to both terms of a fraction not larger than one cannot lower it, so setting $n_4 = 0$ gives a lower bound as well: $\mathrm{Dice}^c \;\ge\; \phi(n_1,n_2) = \frac{2\,(T - n_1)}{N - n_1 + n_2}$.

\emph{Step 2: the worst case.}
$\phi$ does not increase in $n_2$, which only enlarges the denominator, nor in $n_1$, since $\frac{\partial \phi}{\partial n_1} = \frac{2\,(T - N - n_2)}{(N - n_1 + n_2)^2} \;\le\; 0$. Its minimum over $0 \le n_1 \le n_{\mathrm{tp}}$ and $0 \le n_2 \le n_{\mathrm{bg}}$ is therefore at $n_1 = n_{\mathrm{tp}}$, $n_2 = n_{\mathrm{bg}}$, which gives \Cref{eq:dice_lower}.

\emph{Step 3: the drop.}
Subtracting \Cref{eq:dice_lower} from $\mathrm{Dice} = 2T/N$ gives $
    \frac{2T}{N} - \frac{2\,(T - n_{\mathrm{tp}})}{N - n_{\mathrm{tp}} + n_{\mathrm{bg}}}
    = \frac{2\,\bigl[\,n_{\mathrm{tp}}\,(N - T) + n_{\mathrm{bg}}\,T\,\bigr]}{N\,(N - n_{\mathrm{tp}} + n_{\mathrm{bg}})}$,
which is \Cref{eq:dice_bound}.
\end{proof}

\paragraph{Tightness of the bound.}
The bound uses only $\Omega_{\text{risk}}$, $\hat G$ and $G$, and the safe condition gives no guarantee on the pixels of $\Omega_{\text{risk}}$: any of them may change label. Consider the case in which all the at-risk true positives become background, all the at-risk background pixels outside $G$ become foreground, and no other pixel changes. Then $n_1 = n_{\mathrm{tp}}$, $n_2 = n_{\mathrm{bg}}$ and $n_3 = n_4 = 0$, so that $T^c = T - n_{\mathrm{tp}}$ and $N^c = N - n_{\mathrm{tp}} + n_{\mathrm{bg}}$, and both \cref{eq:dice_lower} and \cref{eq:dice_bound} hold with equality. Since this case changes only at-risk pixels, it is consistent with all the information the bound uses. Any bound computed from $\Omega_{\text{risk}}$, $\hat G$ and $G$ alone must therefore hold in this case as well, and so it cannot be smaller than \cref{eq:dice_bound}. This does not mean that an actual corruption produces this case, only that this information cannot exclude it.

%% file: B_datasets.tex
\section{Dataset details and splits}
\label{app:datasets}

This appendix describes the split protocol, the class distributions of the classification datasets and the composition of the segmentation datasets. The size of each dataset and of each split is given in \Cref{tab:datasets}.                                                           \paragraph{Splits.}Each dataset is split 70/10/20 into training, validation and test sets, by class label in classification and by lesion area in segmentation. Each of the five seeds draws a new partition with the same subset sizes. The partition is saved to a file together with a check value, computed from the number of images and from their class labels or lesion areas, so that all stages use the same partition for a given seed.

\paragraph{Classification.}
Kvasir-v2 is balanced, with 1\,000 images in each of its eight classes, whereas Hyper-Kvasir and Kvasir-Capsule are strongly imbalanced. A class with fewer than 20 images cannot give a meaningful 70/10/20 split, so we remove these classes before splitting. \Cref{tab:classes-dropped} lists the five removed classes, three from Hyper-Kvasir and two from Kvasir-Capsule. \Cref{tab:classes-hyperkvasir} shows that the 20 remaining classes of Hyper-Kvasir have between 28 and 1\,148 images. \Cref{tab:classes-kvasir-capsule} shows that, in Kvasir-Capsule, normal clean mucosa accounts for 73\% of the images, while the smallest class, polyps, accounts for 0.1\%.

\input{Table_B1}

\input{Table_B2}
\input{Table_B3}
\paragraph{Segmentation.}
All segmentation tasks are binary, with one lesion mask per image. The four public datasets contain colonoscopy images of polyps. AIRCARE contains head and neck images from four anatomical sites: hypopharynx (39 images), larynx (611), oral cavity (246) and oropharynx (135). We pool the four sites into a single site-agnostic dataset of 1\,031 images, to have more data for training and evaluation.

%% file: Table_B1.tex
\begin{table}[pos=!htbp]
\centering
\footnotesize
\setlength{\tabcolsep}{3pt}
\caption{Classes with fewer than 20 images, removed before the split because they cannot give a meaningful 70/10/20 split.}
\label{tab:classes-dropped}
\begin{tabular*}{\columnwidth}{@{\extracolsep{\fill}}lr@{}}
\toprule
Class & Images \\
\midrule
\multicolumn{2}{@{}l}{\textbf{Hyper-Kvasir}} \\
\hspace{1.2em}Ileum & 9 \\
\hspace{1.2em}Hemorrhoids & 6 \\
\hspace{1.2em}Ulcerative colitis, grade 1--2 & 11 \\
\addlinespace[3pt]
\multicolumn{2}{@{}l}{\textbf{Kvasir-Capsule}} \\
\hspace{1.2em}Ampulla of Vater & 10 \\
\hspace{1.2em}Blood, hematin & 12 \\
\bottomrule
\end{tabular*}
\end{table}

%% file: Table_B2.tex
\newcommand{\tract}[1]{\addlinespace[3pt]\multicolumn{3}{l}{\textbf{#1}}\\}
\newcommand{\category}[1]{\multicolumn{3}{l}{\hspace{0.6em}\emph{#1}}\\}
\newcommand{\cls}[3]{\hspace{1.2em}#1 & #2 & #3\\}

\begin{table}[pos=!htbp]
\centering
\footnotesize
\setlength{\tabcolsep}{3pt}
\caption{The number of images and share of the Hyper-Kvasir dataset for each class, grouped by gastrointestinal tract and category, after the removal of the classes with fewer than 20 images.}
\label{tab:classes-hyperkvasir}
\begin{tabular*}{\columnwidth}{@{\extracolsep{\fill}}lrr@{}}
\toprule
Class & Images & Share (\%) \\
\midrule
\tract{Lower GI tract}
\category{Anatomical landmarks}
\cls{Cecum}{1009}{9.49}
\cls{Retroflex rectum}{391}{3.68}
\category{Pathological findings}
\cls{Polyps}{1028}{9.67}
\cls{Ulcerative colitis, grade 0--1}{35}{0.33}
\cls{Ulcerative colitis, grade 1}{201}{1.89}
\cls{Ulcerative colitis, grade 2}{443}{4.17}
\cls{Ulcerative colitis, grade 2--3}{28}{0.26}
\cls{Ulcerative colitis, grade 3}{133}{1.25}
\category{Quality of mucosal views}
\cls{BBPS 0--1}{646}{6.07}
\cls{BBPS 2--3}{1148}{10.79}
\cls{Impacted stool}{131}{1.23}
\category{Therapeutic interventions}
\cls{Dyed lifted polyps}{1002}{9.42}
\cls{Dyed resection margins}{989}{9.30}
\tract{Upper GI tract}
\category{Anatomical landmarks}
\cls{Pylorus}{999}{9.39}
\cls{Retroflex stomach}{764}{7.18}
\cls{Z-line}{932}{8.76}
\category{Pathological findings}
\cls{Barrett's}{41}{0.39}
\cls{Barrett's, short segment}{53}{0.50}
\cls{Esophagitis A}{403}{3.79}
\cls{Esophagitis B--D}{260}{2.44}
\bottomrule
\end{tabular*}
\end{table}

%% file: Table_B3.tex
\begin{table}[pos=!htbp]
\centering
\footnotesize
\setlength{\tabcolsep}{3pt}
\caption{The number of images and share of the Kvasir-Capsule dataset for each class after the removal of the classes with fewer than 20 images.}
\label{tab:classes-kvasir-capsule}
\begin{tabular*}{\columnwidth}{@{\extracolsep{\fill}}lrr@{}}
\toprule
Class & Images & Share (\%) \\
\midrule
Angiectasia & 866 & 1.83 \\
Blood - fresh & 446 & 0.94 \\
Erosion & 506 & 1.07 \\
Erythema & 159 & 0.34 \\
Foreign body & 776 & 1.64 \\
Ileocecal valve & 4189 & 8.87 \\
Lymphangiectasia & 592 & 1.25 \\
Normal clean mucosa & 34338 & 72.73 \\
Polyp & 55 & 0.12 \\
Pylorus & 1529 & 3.24 \\
Reduced mucosal view & 2906 & 6.15 \\
Ulcer & 854 & 1.81 \\
\bottomrule
\end{tabular*}

\end{table}

%% file: C_lambda.tex
\section{Selection of the regularization coefficient $\lambda$}
\label{app:lambda}

This appendix describes how the coefficient $\lambda$ of \cref{eq:spectral_penalty} is selected, and its effect on the task metric and on the spectral norm of the head.

\paragraph{Setup.}
The coefficient $\lambda$ trades the task metric against the spectral norm $\sigma$ of the head, and therefore against the margin sensitivity $\Gamma$ on which the bound depends. We select it on the validation split only, with the same rule for both tasks. For each task we use a single development dataset, Kvasir-v2 for classification and Kvasir-SEG for segmentation. On it, we train each of the three backbones in the settings H and H+L, for every value of $\lambda$ in the logarithmic grid $\{0, 0.01, 0.03, 0.1, 0.3, 1, 3, 10\}$ and for $n = 5$ seeds. The value $\lambda = 0$ gives H and H+L themselves, and any $\lambda > 0$ gives H+SN and H+L+SN. Training length, batch size and schedule are the same as in the main experiments, so $\lambda$ is selected in the regime in which it is used.

\paragraph{Comparison within seed.}
The variation of the validation metric from one seed to another is often larger than the effect of $\lambda$ itself, because each seed draws a different split.
A direct comparison of the mean metric across values of $\lambda$ would therefore reflect the splits more than $\lambda$.
We remove this effect by comparing runs that share the same seed, and therefore the same split and initialization.
We call a \emph{combination} one backbone trained with one setting, which gives $Q = 6$ combinations, indexed by $q$.
For combination $q$ and seed $s$, the effect of $\lambda$ is measured as the difference from the unregularized run of the same seed, $d_{q,s}(\lambda) = \mathrm{metric}_q(\lambda, s) - \mathrm{metric}_q(0, s)$, and then averaged over the seeds, $\bar d_q(\lambda) = \sum_{s=1}^{n} d_{q,s}(\lambda)/n$.
A value of $\lambda$ is \emph{admissible} for combination $q$ when $\bar d_q(\lambda) \ge -\mathrm{tol}(\lambda)$, i.e., when it does not lower the metric by more than a tolerance.

\paragraph{Tolerance.}
With only five seeds, the noise of a single combination is estimated from just $n-1=4$ values, which is too unstable. We therefore pool the six combinations. For each combination we subtract its own mean from its differences, $r_{q,s} = d_{q,s} - \bar d_q$, so that the real effect of $\lambda$ is removed and the residuals contain only the seed-to-seed noise. The pooled noise variance is $\hat s_{\text{pool}}^2(\lambda) = \sum_{q=1}^{Q}\sum_{s=1}^{n} r_{q,s}^2 / [Q\,(n-1)]$, where the denominator counts the degrees of freedom: the $n$ residuals of a combination sum to zero, so each combination contributes $n-1=4$, for a total of $Q(n-1)=24$.

The noise estimate $\hat s_{\text{pool}}$ describes a single difference $d_{q,s}$, but admissibility is decided on the mean $\bar d_q$ over the $n$ seeds. Averaging $n$ independent differences reduces their standard deviation by a factor $\sqrt{n}$, so the noise to compare with $\bar d_q$ is the standard error $\hat s_{\text{pool}}/\sqrt{n}$. The tolerance is three times this standard error, but never smaller than $\varepsilon = 0.02$, that is, $\mathrm{tol}(\lambda) = \max\{3\,\hat s_{\text{pool}}(\lambda)/\sqrt{n},\, \varepsilon\}$.

The factor of three protects against rejecting a value of $\lambda$ because of noise: if $\lambda$ had no effect, a drop this large would occur only rarely by chance. The floor $\varepsilon$ is two points of accuracy or Dice. It protects against a noise estimate that is accidentally small, which is likely with only five seeds. The floor $\varepsilon$ is the active term for almost every value of $\lambda$. The noise term takes over only in segmentation at large $\lambda$, where the runs become unstable and the seed-to-seed variability is much larger.

A value is admissible overall only if it is admissible for all six combinations and if every smaller value is also admissible. This prevents selecting a larger $\lambda$ that passes only after a smaller one has already failed. The selected $\lambda^\star$ is the largest admissible value.

\paragraph{Selected coefficients.}
\Cref{tab:ablation-lambda-classification,tab:ablation-lambda-segmentation} report the validation metric and the spectral norm of the head for every combination and every value of $\lambda$.
The rule selects $\lambda^\star = 0.3$ in classification and $\lambda^\star = 0.1$ in segmentation, and we use each value in its own task.
The two values do not need to be the same.
The penalty is added to losses of a different nature, a cross-entropy over the classes in classification and a cross-entropy plus a soft Dice term averaged over all pixels in segmentation, so the same $\lambda$ does not give the same regularization strength in the two tasks.
What matters is the resulting reduction of the spectral norm, discussed below.

\input{Table_C1}

\input{Table_C2}

\paragraph{Cost and benefit at $\lambda^\star$.}
The cost of the penalty is the change of the validation metric with respect to $\lambda = 0$, and its benefit is the reduction of the spectral norm of the head.
At $\lambda^\star$, the cost is negligible. The metric decreases by at most $0.25$ accuracy points in classification (DINOv2 with H+L) and $0.70$ Dice points in segmentation (ViT-B with H), well within the tolerance of two points. The only increase, $0.41$ accuracy points for ResNet-34 with H+L, is of the same size as these losses, and we do not interpret it as a real gain.
The benefit is substantial. The spectral norm decreases by 21--40\% in classification and by 30--63\% in segmentation, depending on the combination. For ViT-B with H, for example, it goes from $1.478$ to $0.884$ on Kvasir-v2 and from $1.706$ to $1.068$ on Kvasir-SEG.
Since $\Gamma \le \sqrt{2}\,\sigma$ (\Cref{app:proofs_stability}), the penalty therefore lowers the upper limit on the margin sensitivity of the head at almost no cost in clean performance.

\begin{figure*}[pos=!tp]
\centering
\includegraphics[width=\textwidth]{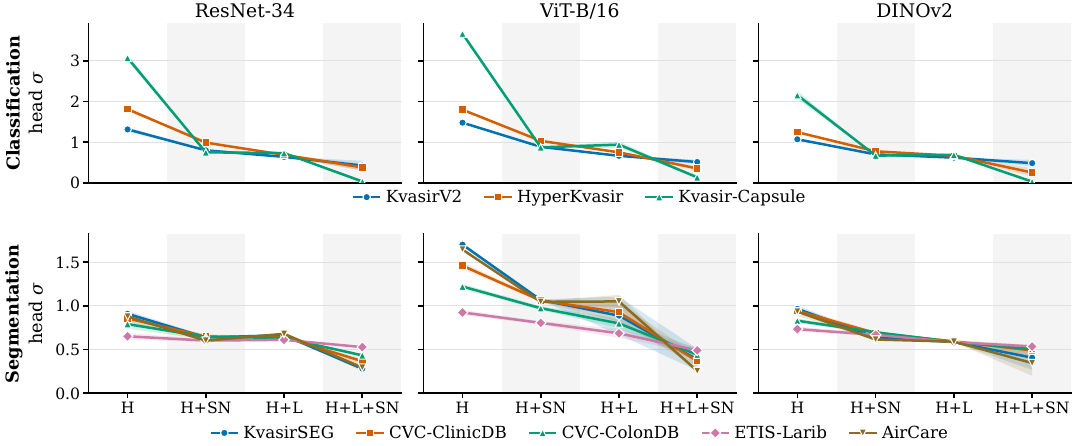}
\caption{Spectral norm $\sigma$ of the head for each fine-tuning configuration and dataset, with the three backbones (columns) and the two tasks (rows). Each line corresponds to one dataset, markers denote the mean over five seeds and the shaded band spans $\pm$ one standard deviation. Shaded columns mark the spectrally regularized configurations (H+SN, H+L+SN). The norm is measured at the best validation epoch.}
\label{fig:head_spectral_norm_full}
\end{figure*}

\paragraph{Robustness of the selection.}
With the last backbone part fine-tuned (H+L), no value on the grid is rejected for any backbone in either task. All the rejections therefore come from the combinations where only the head is trained (H).
A likely explanation is that, when the last backbone part can be trained, the network can compensate for the penalty on the head by changing the earlier weights.
\Cref{fig:head_spectral_norm_full} reports the spectral norm of the head obtained with the selected coefficients on each dataset, which \Cref{fig:head_spectral_norm} averages over the datasets of each task.

%% file: Table_C1.tex
\begin{table*}[pos=t]
  \centering
  \footnotesize
  \setlength{\tabcolsep}{2pt}
  \caption{Validation accuracy and head spectral norm $\sigma$ as a function of the spectral-norm coefficient $\lambda$ on Kvasir-v2 (mean $\pm$ s.d. over 5 seeds).  The last column is the admissibility tolerance. The selected value is in bold.}
  \label{tab:ablation-lambda-classification}
  \begin{tabular*}{\textwidth}{@{\extracolsep{\fill}}lccccccccccccc@{}}
    \toprule
    $\lambda$ & \multicolumn{2}{c}{DINOv2 / head} & \multicolumn{2}{c}{DINOv2 / head+last} & \multicolumn{2}{c}{ResNet / head} & \multicolumn{2}{c}{ResNet / head+last} & \multicolumn{2}{c}{ViT / head} & \multicolumn{2}{c}{ViT / head+last} & \\
    \cmidrule(lr){2-3} \cmidrule(lr){4-5} \cmidrule(lr){6-7} \cmidrule(lr){8-9} \cmidrule(lr){10-11} \cmidrule(lr){12-13}
     & Val.\ Acc. & $\sigma$ & Val.\ Acc. & $\sigma$ & Val.\ Acc. & $\sigma$ & Val.\ Acc. & $\sigma$ & Val.\ Acc. & $\sigma$ & Val.\ Acc. & $\sigma$ & tol \\
    \midrule
    0 & $0.912\pm0.006$ & $1.069$ & $0.953\pm0.008$ & $0.617$ & $0.856\pm0.016$ & $1.313$ & $0.911\pm0.007$ & $0.638$ & $0.892\pm0.009$ & $1.478$ & $0.933\pm0.011$ & $0.663$ & $0.020$ \\
    0.01 & $0.912\pm0.007$ & $1.021$ & $0.950\pm0.007$ & $0.589$ & $0.855\pm0.017$ & $1.235$ & $0.913\pm0.007$ & $0.594$ & $0.891\pm0.009$ & $1.370$ & $0.933\pm0.007$ & $0.621$ & $0.020$ \\
    0.03 & $0.911\pm0.006$ & $0.963$ & $0.952\pm0.007$ & $0.576$ & $0.856\pm0.016$ & $1.189$ & $0.912\pm0.007$ & $0.540$ & $0.892\pm0.009$ & $1.273$ & $0.932\pm0.011$ & $0.593$ & $0.020$ \\
    0.1 & $0.911\pm0.006$ & $0.860$ & $0.950\pm0.009$ & $0.535$ & $0.855\pm0.015$ & $1.023$ & $0.912\pm0.007$ & $0.536$ & $0.891\pm0.009$ & $1.114$ & $0.932\pm0.009$ & $0.480$ & $0.020$ \\
    \textbf{0.3} & $0.910\pm0.006$ & $0.698$ & $0.950\pm0.008$ & $0.489$ & $0.854\pm0.016$ & $0.798$ & $0.915\pm0.007$ & $0.424$ & $0.890\pm0.006$ & $0.884$ & $0.933\pm0.008$ & $0.463$ & $0.020$ \\
    1 & $0.902\pm0.004$ & $0.431$ & $0.950\pm0.008$ & $0.181$ & $0.847\pm0.015$ & $0.509$ & $0.915\pm0.007$ & $0.121$ & $0.871\pm0.008$ & $0.537$ & $0.935\pm0.006$ & $0.290$ & $0.020$ \\
    3 & $0.878\pm0.004$ & $0.252$ & $0.952\pm0.010$ & $0.152$ & $0.823\pm0.015$ & $0.254$ & $0.919\pm0.007$ & $0.014$ & $0.836\pm0.006$ & $0.289$ & $0.933\pm0.008$ & $0.251$ & $0.020$ \\
    10 & $0.847\pm0.012$ & $0.182$ & $0.948\pm0.008$ & $0.132$ & $0.790\pm0.015$ & $0.103$ & $0.919\pm0.010$ & $0.005$ & $0.808\pm0.008$ & $0.114$ & $0.932\pm0.007$ & $0.224$ & $0.020$ \\
    \bottomrule
  \end{tabular*}
\end{table*}

%% file: Table_C2.tex
\begin{table*}[pos=t]
  \centering
  \footnotesize
  \setlength{\tabcolsep}{2pt}
  \caption{Validation Dice and head spectral norm $\sigma$ as a function of the spectral-norm coefficient $\lambda$ on Kvasir-SEG (mean $\pm$ s.d. over 5 seeds). The last column is the admissibility tolerance. The selected value is in bold.}
  \label{tab:ablation-lambda-segmentation}
  \begin{tabular*}{\textwidth}{@{\extracolsep{\fill}}lccccccccccccc@{}}
    \toprule
    $\lambda$ & \multicolumn{2}{c}{DINOv2 / head} & \multicolumn{2}{c}{DINOv2 / head+last} & \multicolumn{2}{c}{ResNet / head} & \multicolumn{2}{c}{ResNet / head+last} & \multicolumn{2}{c}{ViT / head} & \multicolumn{2}{c}{ViT / head+last} & \\
    \cmidrule(lr){2-3} \cmidrule(lr){4-5} \cmidrule(lr){6-7} \cmidrule(lr){8-9} \cmidrule(lr){10-11} \cmidrule(lr){12-13}
     & Dice & $\sigma$ & Dice & $\sigma$ & Dice & $\sigma$ & Dice & $\sigma$ & Dice & $\sigma$ & Dice & $\sigma$ & tol \\
    \midrule
    0 & $0.793\pm0.013$ & $0.970$ & $0.887\pm0.013$ & $0.590$ & $0.488\pm0.029$ & $0.917$ & $0.731\pm0.007$ & $0.662$ & $0.755\pm0.013$ & $1.706$ & $0.821\pm0.012$ & $0.928$ & $0.020$ \\
    0.01 & $0.793\pm0.013$ & $0.926$ & $0.887\pm0.016$ & $0.567$ & $0.488\pm0.029$ & $0.880$ & $0.733\pm0.006$ & $0.566$ & $0.755\pm0.013$ & $1.614$ & $0.820\pm0.012$ & $0.692$ & $0.020$ \\
    0.03 & $0.793\pm0.013$ & $0.851$ & $0.890\pm0.015$ & $0.516$ & $0.488\pm0.029$ & $0.813$ & $0.732\pm0.008$ & $0.479$ & $0.754\pm0.014$ & $1.454$ & $0.819\pm0.011$ & $0.541$ & $0.020$ \\
    \textbf{0.1} & $0.792\pm0.014$ & $0.639$ & $0.889\pm0.013$ & $0.359$ & $0.487\pm0.028$ & $0.639$ & $0.732\pm0.007$ & $0.283$ & $0.748\pm0.014$ & $1.068$ & $0.817\pm0.012$ & $0.347$ & $0.020$ \\
    0.3 & $0.782\pm0.015$ & $0.407$ & $0.888\pm0.015$ & $0.162$ & $0.478\pm0.026$ & $0.417$ & $0.734\pm0.008$ & $0.067$ & $0.720\pm0.016$ & $0.637$ & $0.813\pm0.012$ & $0.313$ & $0.020$ \\
    1 & $0.762\pm0.016$ & $0.334$ & $0.886\pm0.015$ & $0.097$ & $0.410\pm0.018$ & $0.256$ & $0.731\pm0.010$ & $0.010$ & $0.615\pm0.017$ & $0.368$ & $0.808\pm0.012$ & $0.244$ & $0.020$ \\
    3 & $0.732\pm0.017$ & $0.261$ & $0.884\pm0.017$ & $0.119$ & $0.305\pm0.016$ & $0.250$ & $0.725\pm0.012$ & $0.004$ & $0.407\pm0.019$ & $0.276$ & $0.805\pm0.012$ & $0.207$ & $0.026$ \\
    10 & $0.639\pm0.024$ & $0.242$ & $0.881\pm0.016$ & $0.128$ & $0.116\pm0.052$ & $0.411$ & $0.721\pm0.012$ & $0.002$ & $0.130\pm0.074$ & $0.482$ & $0.800\pm0.013$ & $0.236$ & $0.062$ \\
    \bottomrule
  \end{tabular*}
\end{table*}

%% file: D_placement.tex
\section{Placement of the corruption}
\label{app:per_task}
This appendix supports \Cref{sec:res_placement}. \Cref{fig:geometry} pools the classification and the segmentation sweeps, which is possible because the damage is measured relative to the clean metric of each model. This appendix reports the comparison between encircling and scattered masks separately for each task, and the comparison restricted to the segmentation images in which the corrupted region does not overlap the lesion. The conclusions of \Cref{sec:res_placement} hold in both tasks, and the two tasks differ mainly in the size of the geometry effect.

\begin{figure*}[pos=!tp]
\centering
\begin{subfigure}[t]{0.48\textwidth}
\centering
\includegraphics[width=\linewidth]{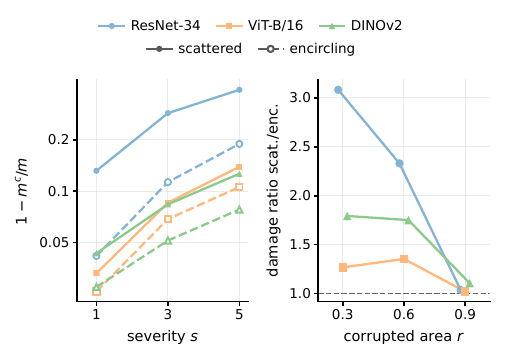}
\caption{Classification: relative accuracy drop.}
\label{fig:geometry_cls}
\end{subfigure}\hfill
\begin{subfigure}[t]{0.48\textwidth}
\centering
\includegraphics[width=\linewidth]{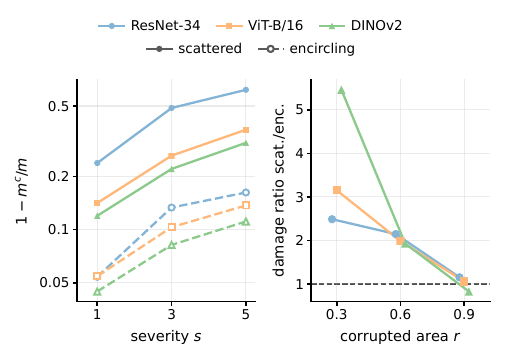}
\caption{Segmentation: relative Dice drop.}
\label{fig:geometry_seg}
\end{subfigure}
\caption{Per-task version of \Cref{fig:geometry}, for classification in (a) and segmentation in (b). In each subfigure, the left panel shows the mean damage $1 - m^c/m$ against the severity for $r \leq 0.6$ on a logarithmic axis, with solid lines for scattered and dashed lines for encircling masks. The right panel shows the median ratio of scattered to encircling damage against the corrupted area, where the dashed line at 1 means that the placement does not matter.}
\label{fig:geometry_per_task}
\end{figure*}

\paragraph{Mask geometry.}
\Cref{fig:geometry_per_task} is the per-task version of \Cref{fig:geometry}, on which the per-task statements of \Cref{sec:res_placement} are based. In both tasks, scattered masks cause more damage than encircling ones at every severity for $r \le 0.6$, and the ratio between the two returns to about one at $r = 0.9$. The median ratio at $r = 0.3$ is 2.5--5.5 in segmentation, depending on the backbone, against 1.3--3.1 in classification.

ViT-B, which shows the smallest gap in classification, has a median ratio of 1.3 at $r = 0.3$ and 1.4 at $r = 0.6$. For this backbone, the gap comes from the superpixel masks, while the patch-based masks cause on average slightly less damage than the encircling ones. A possible reason is that the patches are aligned with the token grid of ViT-B, so that each patch corrupts a few whole tokens and leaves the others intact.

\paragraph{Position of the lesion in segmentation.}
This paragraph details the comparison of \Cref{sec:res_placement} restricted to the segmentation images in which the corrupted region does not overlap the lesion. The segmentation sweep records the Dice drop separately for three groups of images: no overlap, partial overlap, and lesion entirely inside the corrupted region. An image is in the first group when at most 1\% of the lesion is corrupted, and in the third when at least 99\% is. Since the mask changes from run to run, the same image can fall into different groups in different runs. The same groups are used in \Cref{app:drift_damage}.

The comparison uses the first group and the same pairs of runs as \Cref{fig:geometry}, restricted to segmentation. The pairs range over the five segmentation datasets, four settings, five seeds, four corruption types and three severities, which gives 1\,200 pairs per backbone at $r = 0.3$. In each run, the Dice drop is averaged over the test images of the first group, and the two scattered masks are averaged. Each geometry is evaluated on its own images without overlap, so the two sets of images differ. At $r = 0.6$, a scattered mask rarely avoids the lesion, so the first group is often small, and only 892 pairs per backbone remain. At $r = 0.9$, the group is empty for almost all scattered runs, and the comparison is not possible.

\Cref{tab:geometry_none} reports the results. At $r = 0.3$, the encircling mask causes the lower mean Dice drop for every backbone, and is the less damaging one in 58--81\% of the pairs. At $r = 0.6$, its mean Dice drop is still lower, but the share of pairs falls to about one half for ResNet-34 and ViT-B, since few images remain in which a scattered mask avoids the lesion.

\input{Table_D1}

%% file: Table_D1.tex
\begin{table}[pos=!htbp]
\centering
\footnotesize
\setlength{\tabcolsep}{3pt}

\caption{Mean Dice drop under encircling and scattered masks of equal corrupted area, on the segmentation images in which the corrupted region does not overlap the lesion. \emph{Share} is the fraction of pairs of runs in which the encircling mask causes the smaller drop. The case $r = 0.9$ is omitted, since almost no scattered run has images without overlap.}
\label{tab:geometry_none}
\begin{tabular*}{\columnwidth}{@{\extracolsep{\fill}}lrrrrrr@{}}
\toprule
& \multicolumn{3}{c}{$r = 0.3$} & \multicolumn{3}{c}{$r = 0.6$} \\
\cmidrule(lr){2-4}\cmidrule(lr){5-7}
Backbone & enc. & scat. & share & enc. & scat. & share \\
\midrule
ResNet-34 & 0.032 & 0.063 & 64\% & 0.050 & 0.058 & 50\% \\
ViT-B/16  & 0.027 & 0.045 & 58\% & 0.045 & 0.056 & 48\% \\
DINOv2    & 0.009 & 0.063 & 81\% & 0.027 & 0.097 & 61\% \\
\bottomrule
\end{tabular*}
\end{table}

%% file: E_propagation.tex
\section{Propagation in the feature space}
\label{app:propagation}

This appendix supports \Cref{sec:res_propagation}. It gives the drift inside and outside the corrupted region separately for each task. It then repeats the analysis with the MSE in place of the angular distortion.

\begin{figure*}[pos=t]
\centering
\begin{subfigure}[t]{\textwidth}
\centering
\includegraphics[width=0.9\textwidth]{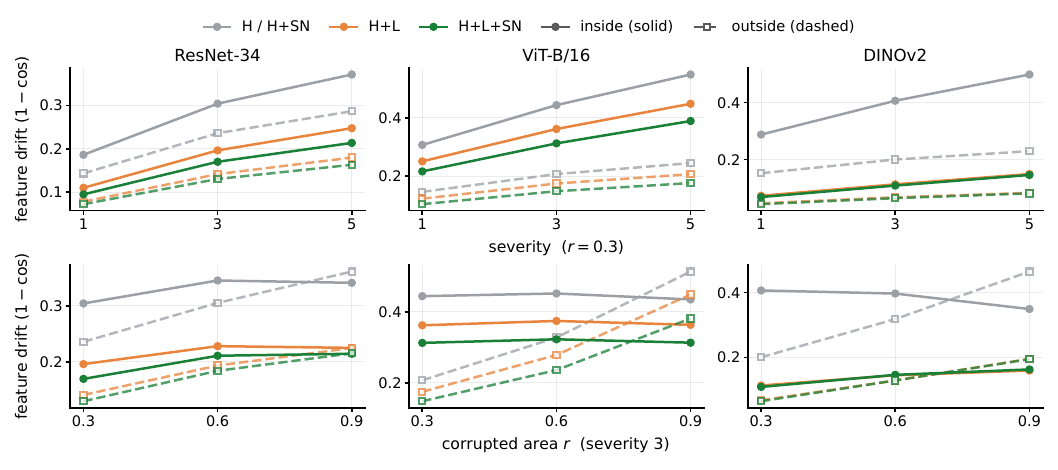}
\caption{Classification.}
\label{fig:dose_cls}
\end{subfigure}

\vspace{2mm}
\begin{subfigure}[t]{\textwidth}
\centering
\includegraphics[width=0.9\textwidth]{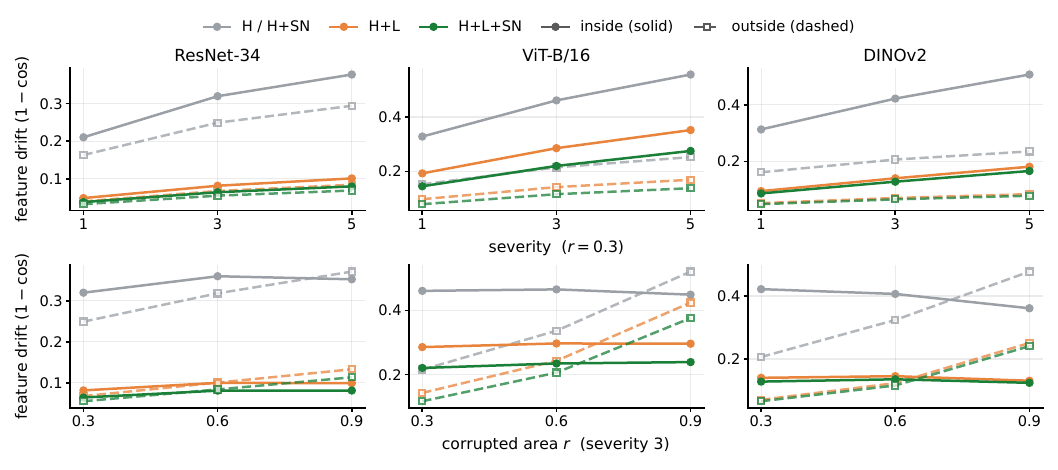}
\caption{Segmentation.}
\label{fig:dose_seg}
\end{subfigure}
\caption{Per-task version of \Cref{fig:dose}, for classification in (a) and segmentation in (b), with the same layout. Color encodes the fine-tuning setting, and values are averaged over corruption types, mask geometries, datasets and five seeds.}
\label{fig:dose_per_task}
\end{figure*}

\paragraph{Results for each task.}
\Cref{fig:dose_cls,fig:dose_seg} show the drift of \Cref{fig:dose} separately for classification and segmentation. The two tasks follow the same trends. In the top rows, the drift inside and outside the corrupted region grows with the severity. In the bottom rows, the drift inside stays almost constant as the corrupted area grows, while the drift outside grows. At $r = 0.9$, the drift outside reaches or exceeds the drift inside, for every backbone and fine-tuning setting.

\paragraph{Mean squared error.}
\label{app:mse}
To check that the results of \Cref{sec:res_propagation} do not depend on the distance, we repeat the analysis with the MSE of \Cref{sec:corruption_metrics}. We weight it with $P^{\mathrm{corr}}$ and $P^{\mathrm{clean}}$ and we call the two terms $\mathrm{MSE}_{\mathrm{in}}$ and $\mathrm{MSE}_{\mathrm{out}}$. The leakage ratio becomes $R^{\mathrm{MSE}}_{\mathrm{leak}} = \mathrm{MSE}_{\mathrm{out}} / \mathrm{MSE}_{\mathrm{in}}$. The MSE depends on the norm of the features, which differs by two orders of magnitude across the backbones. We therefore compare MSE values only within each backbone.

\begin{figure*}[pos=t]
\centering
\includegraphics[width=0.9\textwidth]{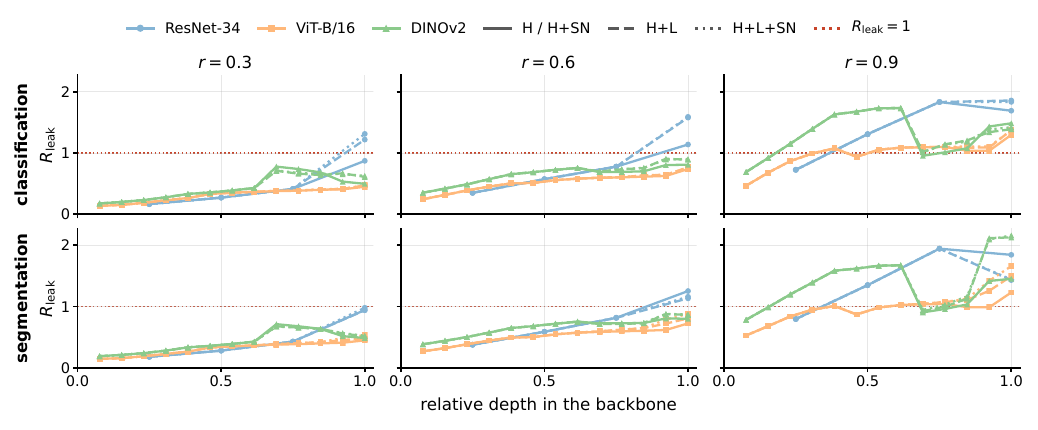}
\caption{MSE version of \Cref{fig:leakage}, with the leakage ratio $R^{\mathrm{MSE}}_{\mathrm{leak}} = \mathrm{MSE}_{\mathrm{out}} / \mathrm{MSE}_{\mathrm{in}}$ and the same layout and averaging.}
\label{fig:leakage_mse}
\end{figure*}

\Cref{fig:leakage_mse} shows that $R^{\mathrm{MSE}}_{\mathrm{leak}}$ is higher at the head input than at the first layer, in every backbone and at every corrupted ratio. As with the angular distortion, it grows more for ResNet-34 than for the two Transformers. At $r = 0.3$, the ratio of ResNet-34 reaches about one at the head input, so the uncorrupted region is as distorted as the corrupted one.

\begin{figure*}[pos=t]
\centering
\includegraphics[width=0.9\textwidth]{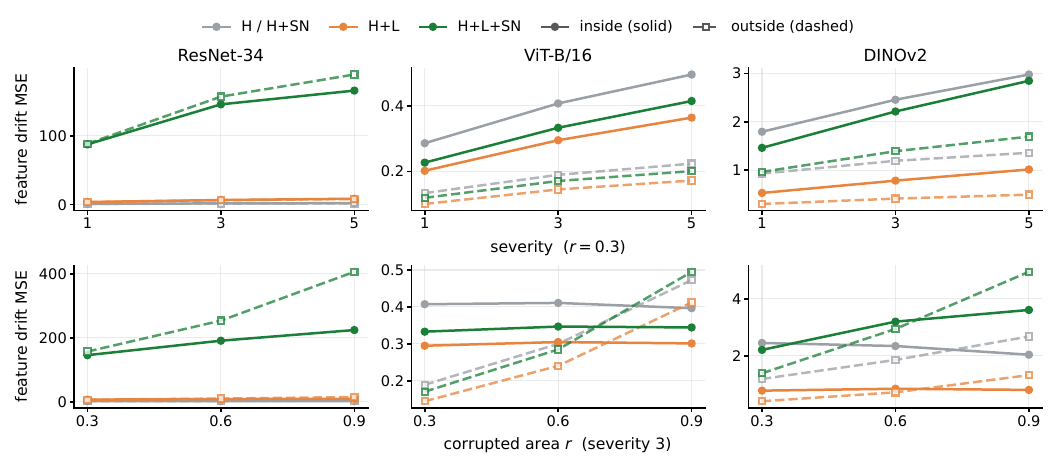}
\caption{MSE version of \Cref{fig:dose}, with $\mathrm{MSE}_{\mathrm{in}}$ and $\mathrm{MSE}_{\mathrm{out}}$ in place of the angular terms and the same layout as \Cref{fig:dose_cls}. Vertical scales differ across backbones because the MSE depends on the norm of the features.}
\label{fig:dose_mse}
\end{figure*}

\Cref{fig:dose_mse} shows that both terms grow with the severity. As the corrupted area grows, $\mathrm{MSE}_{\mathrm{out}}$ grows in every backbone. $\mathrm{MSE}_{\mathrm{in}}$ stays almost constant for ViT-B and DINOv2, and grows moderately for ResNet-34. The two terms therefore follow the same trends as the angular terms, and the results on propagation do not depend on the distance. 

%% file: F_drift_damage.tex
\section{Correlation between drift and damage}
\label{app:drift_damage}

This appendix supports \Cref{sec:res_damage}. \Cref{fig:predicts} shows that, at $r = 0.3$, the drift outside the corrupted region follows the damage better than the drift inside it. Here we check how large the correlations are, and whether this result depends on the severity, the mask geometry, the position of the lesion or the distance. As in \Cref{fig:predicts}, we compute each correlation for one trained model, over the corruptions of the grid at a fixed corrupted ratio.

\paragraph{Mean correlations.}
\Cref{fig:predicts} gives only the share of models for which each term is the better predictor. \Cref{tab:predicts_all} gives the mean value of the correlations for each backbone and ratio, together with the correlation for the drift over the whole image. In classification, all the correlations are high, between 0.69 and 0.97, so each term orders the corruptions almost as the damage does. The outside term is clearly better at $r = 0.3$. The difference shrinks at $r = 0.6$ and reverses at $r = 0.9$, as in \Cref{fig:predicts}. The correlation of the whole-image drift is always close to that of the better term, so the whole-image drift is sufficient to rank the corruptions. In segmentation, on the images without overlap, the correlations are moderate, between 0.10 and 0.66, and the outside term is the better predictor at every ratio. The whole-image drift is close to the outside term only at $r = 0.3$. At the larger ratios it falls well below it, since the corrupted region, whose drift does not follow the damage, covers a larger part of the image. The split into an inside and an outside term therefore matters most when the corrupted region does not contain the lesion.

\input{Table_F1}

\paragraph{Severity and mask geometry.}
\label{app:drift_damage_controls}
A high correlation could also come from a single factor of the grid. Within a model, both the drift and the damage grow with the severity. The mask geometry changes the outside drift much more than the inside drift. Either factor alone could therefore favor the outside term. \Cref{tab:predicts_versions} repeats the comparison in classification on subsets of the grid in which one factor is fixed. At $r = 0.3$, the outside term remains the better predictor for most models at fixed severity and at fixed geometry. In the pairs that differ only in the mask, the change of the outside drift follows the change of the damage for most ResNet-34 and DINOv2 models, but only for 58\% of the ViT-B models. But ViT-B is also the backbone with the smallest geometry effect (\Cref{app:per_task}). At $r = 0.6$, the result depends on the backbone. At $r = 0.9$, the inside term is the better predictor in all subsets.

\input{Table_F2}

\paragraph{Position of the lesion in segmentation.}
In segmentation, \Cref{fig:predicts} and \Cref{tab:predicts_all} use only the images whose lesion is not corrupted. \Cref{tab:predicts_overlap} extends the comparison to the other two overlap groups of \Cref{app:per_task}. Without overlap, the outside term has the higher mean correlation for every backbone and ratio, except for ResNet-34 at $r = 0.3$, where the two terms are equal. With a partial overlap, the two terms are close for every backbone. When the lesion lies entirely inside the corrupted region, the inside term is the better predictor for most models. The better predictor therefore moves with the lesion, from the outside to the inside term. At $r = 0.3$, a corrupted region rarely contains a whole lesion, so the full-overlap group is missing.

\input{Table_F3}

\begin{figure*}[pos=t]
\centering
\includegraphics[width=\textwidth]{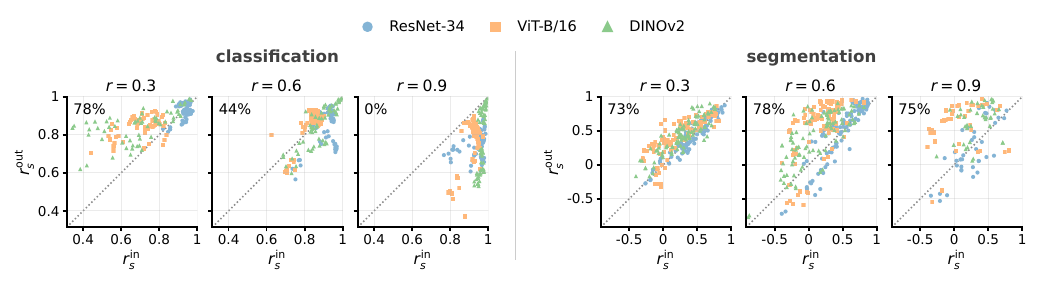}
\caption{The MSE version of \Cref{fig:predicts}, with the same layout: Spearman rank correlation between the task damage and the drift measured with the MSE, inside ($\mathrm{MSE}_{\mathrm{in}}$, horizontal axis) and outside ($\mathrm{MSE}_{\mathrm{out}}$, vertical axis) the corrupted region.}
\label{fig:predicts_mse}
\end{figure*}

\paragraph{Mean squared error.}
All the results above use the angular distortion. \Cref{fig:predicts_mse} repeats \Cref{fig:predicts} with the MSE. In classification at $r = 0.3$, 78\% of the models lie above the diagonal, against 97\% with the angular distortion. The difference comes from ResNet-34. Its points lie close to the diagonal, so $\mathrm{MSE}_{\mathrm{in}}$ and $\mathrm{MSE}_{\mathrm{out}}$ have almost the same correlation with the accuracy drop. A possible reason is that the MSE weights each location by the squared change of its features. On the coarse $7 \times 7$ grid of ResNet-34, a few locations with large activations then dominate both terms. The points of ViT-B and DINOv2 stay above the diagonal. At the larger ratios and in segmentation, the results are close to those with the angular distortion. This dependence on the distance is one more reason to use the angular distortion in the body of the paper.

%% file: Table_F1.tex
\begin{table}[pos=!htbp]
\centering
\footnotesize
\setlength{\tabcolsep}{3pt}
\caption{Spearman correlation between the task damage and the angular drift inside the corrupted region ($r_s^{\mathrm{in}}$), outside it ($r_s^{\mathrm{out}}$) and over the whole image ($r_s^{\mathrm{all}}$), averaged over the models of each backbone. Each correlation is computed for one model over the corruption grid at a fixed $r$, as in \Cref{fig:predicts}. In segmentation, the drift and the Dice drop are computed on the images in which the corrupted region does not overlap the lesion. The larger of $r_s^{\mathrm{in}}$ and $r_s^{\mathrm{out}}$ is in bold.}
\label{tab:predicts_all}
\begin{tabular*}{\columnwidth}{@{\extracolsep{\fill}}lllccc@{}}
\toprule
Task & $r$ & Backbone & $r_s^{\mathrm{in}}$ & $r_s^{\mathrm{out}}$ & $r_s^{\mathrm{all}}$ \\
\midrule
\multirow{9}{*}{Classification} & 0.3 & ResNet-34 & 0.82 & \textbf{0.94} & 0.92 \\
 & 0.3 & ViT-B/16 & 0.69 & \textbf{0.84} & 0.85 \\
 & 0.3 & DINOv2 & 0.71 & \textbf{0.85} & 0.82 \\
 & 0.6 & ResNet-34 & 0.91 & \textbf{0.95} & 0.94 \\
 & 0.6 & ViT-B/16 & 0.81 & \textbf{0.84} & 0.88 \\
 & 0.6 & DINOv2 & \textbf{0.89} & 0.86 & 0.90 \\
 & 0.9 & ResNet-34 & \textbf{0.94} & 0.92 & 0.94 \\
 & 0.9 & ViT-B/16 & \textbf{0.91} & 0.77 & 0.92 \\
 & 0.9 & DINOv2 & \textbf{0.97} & 0.81 & 0.97 \\
\midrule
\multirow{9}{*}{Segmentation} & 0.3 & ResNet-34 & 0.42 & \textbf{0.42} & 0.43 \\
 & 0.3 & ViT-B/16 & 0.24 & \textbf{0.41} & 0.38 \\
 & 0.3 & DINOv2 & 0.30 & \textbf{0.44} & 0.40 \\
 & 0.6 & ResNet-34 & 0.40 & \textbf{0.51} & 0.47 \\
 & 0.6 & ViT-B/16 & 0.16 & \textbf{0.57} & 0.37 \\
 & 0.6 & DINOv2 & 0.12 & \textbf{0.42} & 0.22 \\
 & 0.9 & ResNet-34 & 0.23 & \textbf{0.37} & 0.27 \\
 & 0.9 & ViT-B/16 & 0.10 & \textbf{0.59} & 0.18 \\
 & 0.9 & DINOv2 & 0.35 & \textbf{0.66} & 0.46 \\
\bottomrule
\end{tabular*}
\end{table}

%% file: Table_F2.tex
\begin{table}[pos=!htbp]
\centering
\footnotesize
\setlength{\tabcolsep}{3pt}
\caption{Share of classification models for which the outside drift is the better predictor of the damage ($r_s^{\mathrm{out}} > r_s^{\mathrm{in}}$), for four subsets of the corruption grid. \emph{All}: the 36 corruptions of the grid, as in \Cref{fig:predicts}. \emph{Fixed geometry}: the 12 corruptions of one mask geometry, averaged over the three geometries. \emph{Fixed severity}: the 12 corruptions of one severity, averaged over the three severities. \emph{Pairs}: the 12 differences between a scattered and an encircling mask with the same corruption type and severity.}
\label{tab:predicts_versions}
\begin{tabular*}{\columnwidth}{@{\extracolsep{\fill}}llcccc@{}}
\toprule
Backbone & $r$ & All & Fixed geometry & Fixed severity & Pairs \\
\midrule
\multirow{3}{*}{ResNet-34} & 0.3 & 1.00 & 0.70 & 1.00 & 0.83 \\
 & 0.6 & 0.80 & 0.70 & 0.75 & 0.78 \\
 & 0.9 & 0.27 & 0.38 & 0.18 & 0.38 \\
\midrule
\multirow{3}{*}{ViT-B/16} & 0.3 & 0.95 & 0.98 & 0.97 & 0.58 \\
 & 0.6 & 0.77 & 0.47 & 1.00 & 0.25 \\
 & 0.9 & 0.00 & 0.03 & 0.03 & 0.20 \\
\midrule
\multirow{3}{*}{DINOv2} & 0.3 & 0.95 & 0.73 & 0.98 & 0.90 \\
 & 0.6 & 0.38 & 0.18 & 0.57 & 0.87 \\
 & 0.9 & 0.00 & 0.05 & 0.02 & 0.35 \\
\bottomrule
\end{tabular*}
\end{table}

%% file: Table_F3.tex
\begin{table}[pos=!htbp]
\centering
\footnotesize
\setlength{\tabcolsep}{3pt}
\caption{Spearman correlation between the drift and the Dice drop in segmentation, for the partial and full overlap groups of \Cref{app:per_task} and computed on the test images of the group. The group without overlap is in \Cref{tab:predicts_all}. $r_s^{\mathrm{in}}$ and $r_s^{\mathrm{out}}$ are averaged over the models, and the larger of the two is in bold. \emph{Out better} counts the models for which the outside term is the better predictor.}
\label{tab:predicts_overlap}
\begin{tabular*}{\columnwidth}{@{\extracolsep{\fill}}lllccc@{}}
\toprule
Overlap & $r$ & Backbone & $r_s^{\mathrm{in}}$ & $r_s^{\mathrm{out}}$ & out better \\
\midrule
\multirow{9}{*}{partial} & 0.3 & ResNet-34 & 0.76 & \textbf{0.78} & 73/100 \\
 & 0.3 & ViT-B/16 & \textbf{0.75} & 0.70 & 24/100 \\
 & 0.3 & DINOv2 & 0.82 & \textbf{0.88} & 76/100 \\
 & 0.6 & ResNet-34 & \textbf{0.82} & 0.81 & 45/100 \\
 & 0.6 & ViT-B/16 & 0.81 & \textbf{0.81} & 60/100 \\
 & 0.6 & DINOv2 & \textbf{0.89} & 0.82 & 14/100 \\
 & 0.9 & ResNet-34 & \textbf{0.80} & 0.79 & 49/100 \\
 & 0.9 & ViT-B/16 & \textbf{0.86} & 0.77 & 21/100 \\
 & 0.9 & DINOv2 & \textbf{0.86} & 0.79 & 21/100 \\
\midrule
\multirow{6}{*}{full} & 0.6 & ResNet-34 & \textbf{0.30} & 0.25 & 6/25 \\
 & 0.6 & ViT-B/16 & \textbf{0.56} & 0.43 & 5/28 \\
 & 0.6 & DINOv2 & \textbf{0.67} & 0.42 & 0/28 \\
 & 0.9 & ResNet-34 & \textbf{0.75} & 0.66 & 19/100 \\
 & 0.9 & ViT-B/16 & \textbf{0.86} & 0.70 & 2/100 \\
 & 0.9 & DINOv2 & \textbf{0.85} & 0.64 & 8/100 \\
\bottomrule
\end{tabular*}
\end{table}

%% file: G_certificate.tex
\section{Additional results of the margin-based analysis}
\label{app:certificate}
This appendix supports \Cref{sec:res_guarantees}. It splits the at-risk pixels of segmentation into those inside and outside the corrupted region, and repeats the analysis under two global corruptions, which produce a small and a large feature drift.

\begin{figure*}[pos=!tp]
\centering
\includegraphics[width=\textwidth]{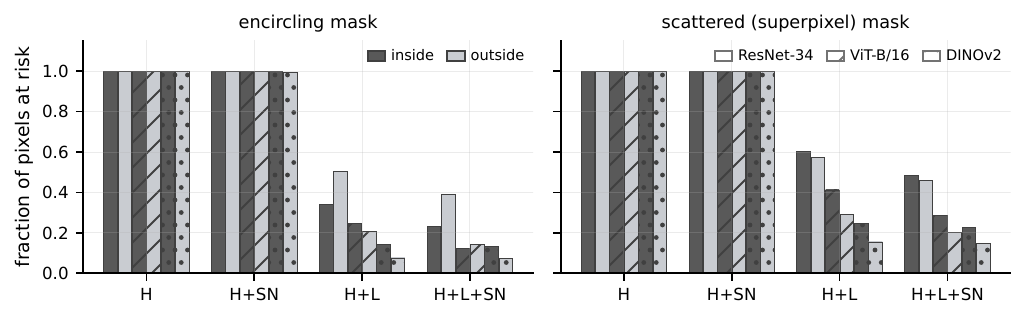}
\caption{Fraction of at-risk pixels in segmentation inside and outside the corrupted region, for the corruptions of \Cref{fig:certificate_localized}. Dark bars are pixels inside the region and light bars pixels outside it. The pattern encodes the backbone, plain for ResNet-34, hatched for ViT-B/16 and dotted for DINOv2.}
\label{fig:certificate_localized_inout}
\end{figure*}

\paragraph{Inside and outside the corrupted region.}
\Cref{fig:certificate_localized_inout} divides the at-risk pixels of \Cref{fig:certificate_localized} into pixels inside and outside the corrupted region. With a frozen backbone, almost all pixels are at risk in both regions. With the last block fine-tuned, the at-risk rate falls in both regions. Outside the corrupted region, however, it does not drop to zero for any backbone. A localized corruption therefore puts at risk also pixels that it does not touch. ResNet-34 has the highest rate in both regions. The scattered mask puts more pixels at risk than the encircling mask in both regions. Outside the corrupted region, the at-risk rate is about half of the inside rate for DINOv2, and it exceeds the inside rate only under the encircling mask, for ResNet-34 and, with H+L+SN, for ViT-B.

\begin{figure*}[pos=t]
\centering
\includegraphics[width=\textwidth]{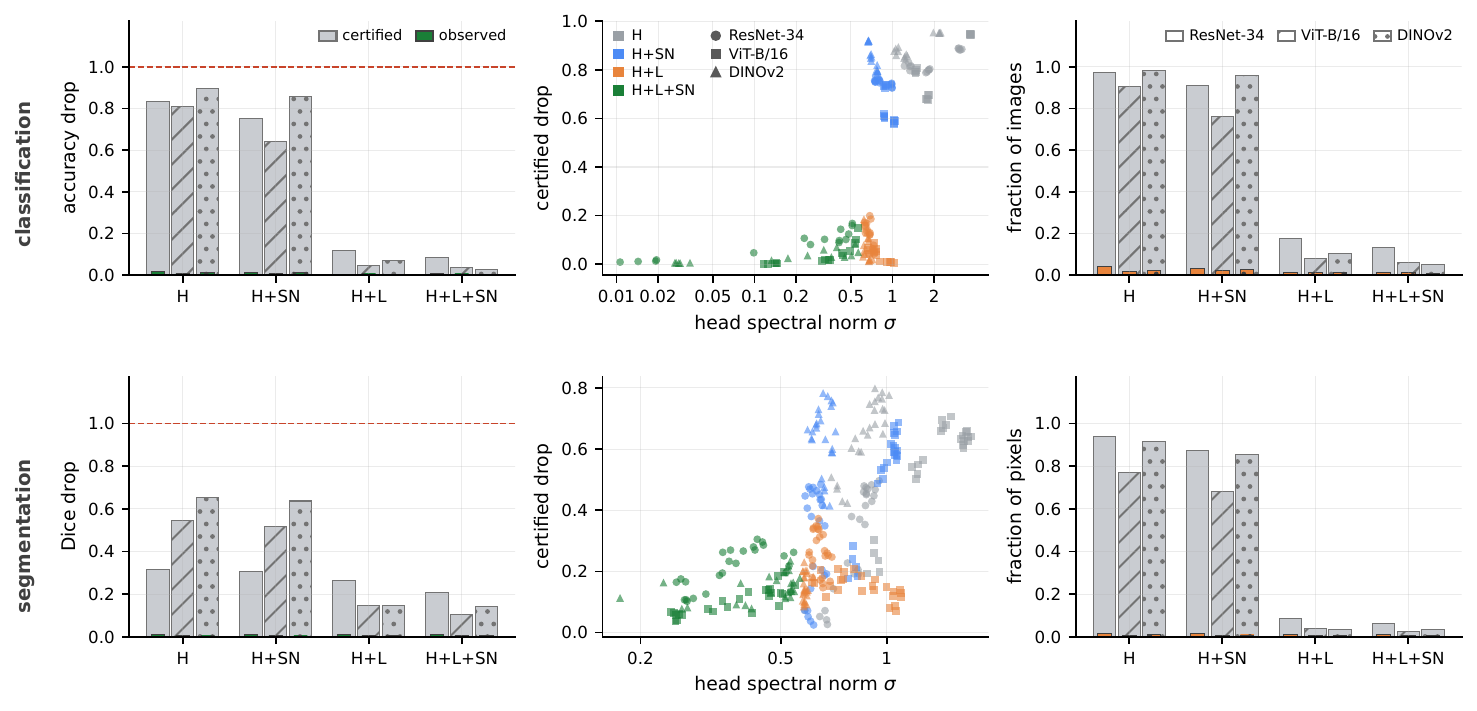}
\caption{Certified and observed degradation under global Gaussian noise with $\varepsilon = 0.01$, in classification in the top row and segmentation in the bottom row. The left panels show the certified drop in grey and the observed drop in green for each fine-tuning setting. The middle panels plot the certified drop against the spectral norm $\sigma$ of the head on a logarithmic axis, one point per run, with color for the setting and marker for the backbone. The right panels show the fraction of at-risk units in grey and of units whose prediction changed in orange. The pattern of the bars encodes the backbone as in \Cref{fig:certificate_localized_inout}. Units are images in classification and pixels of the predicted mask in segmentation.}
\label{fig:certificate}
\end{figure*}

\paragraph{Global Gaussian noise.}
\label{app:certificate_global}
\Cref{fig:certificate} gives the results under global Gaussian noise of standard deviation $\varepsilon = 0.01$, milder than the lowest severity of the grid. With a frozen backbone, the bound is vacuous in both tasks. Almost all images and most pixels are at risk, and the certified drop is close to the clean metric. With the last block fine-tuned, the at-risk rate falls and the bound becomes informative. The middle panels show that a smaller spectral norm alone does not give a tighter bound. The H+SN runs have a smaller $\sigma$ than the H runs, but a similar certified drop. The bound decreases only when the last block is fine-tuned, and the penalty then lowers it further.

\begin{figure*}[pos=!tp]
\centering
\includegraphics[width=\textwidth]{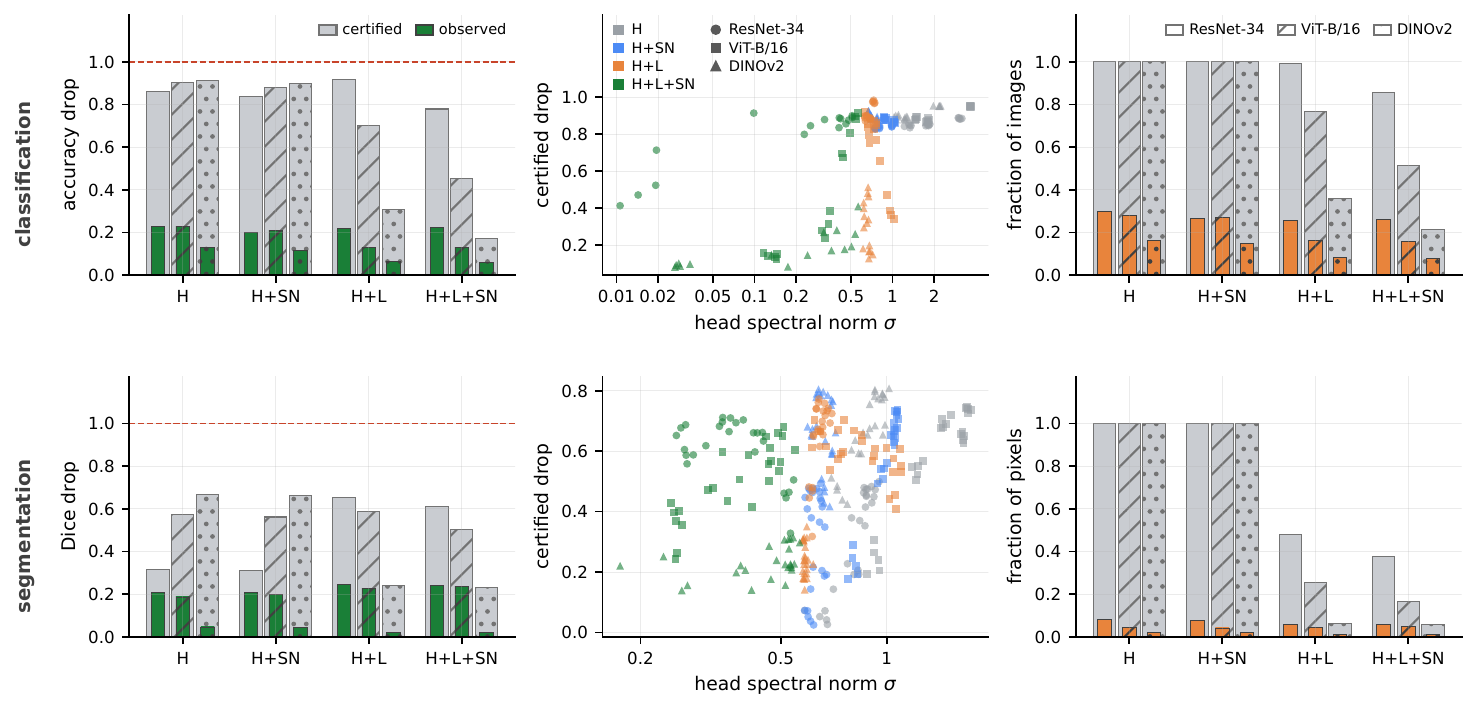}
\caption{Certified and observed degradation under a global contrast change of severity 3, in classification (top) and segmentation (bottom), with the same layout as \Cref{fig:certificate}.}
\label{fig:certificate_contrast}
\end{figure*}

\paragraph{Global contrast change.}
\label{app:certificate_contrast}
A global contrast change of severity 3 moves the features much more than the Gaussian noise. It therefore tests the bound under a large drift. \Cref{fig:certificate_contrast} gives the results. With a frozen backbone, all units are at risk, as under Gaussian noise. With H+L+SN, the result depends on the backbone. For DINOv2, about one fifth of the images and few pixels are at risk, and the bound stays informative. For ResNet-34 and ViT-B, many units stay at risk, and the certified drop is a large part of the clean metric. These two backbones also have the largest observed drop. The bound is therefore loosest where the features drift the most. The penalty (H+L $\to$ H+L+SN) reduces the at-risk rate for every backbone in both tasks, while the observed drop changes by less than 0.01.

%% file: H_adaptation.tex
\section{Observed robustness of the fine-tuning settings}
\label{app:adaptation}
This appendix reports the effect of the four fine-tuning settings on the robustness observed over the corruption grid of \Cref{sec:setup_models}, which complements the worst-case bound of \Cref{sec:res_guarantees}

\begin{figure*}[pos=!tp]
\centering
\includegraphics[width=\textwidth]{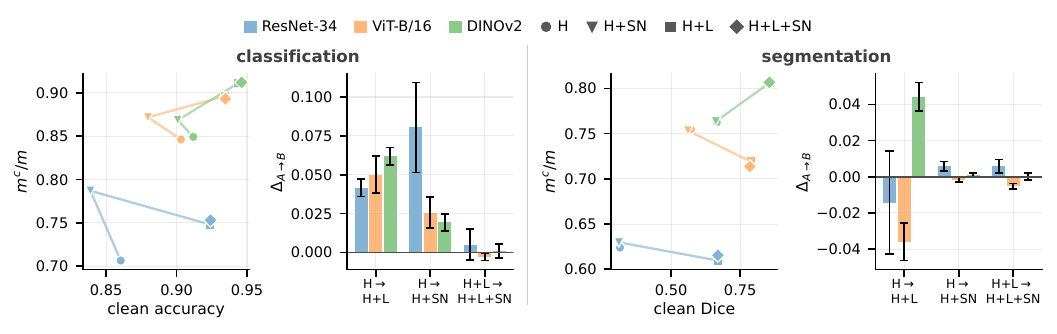}
\caption{Clean metric $m$ and retained fraction $m^{c}/m$ of the four fine-tuning settings, in classification (left, accuracy) and segmentation (right, Dice). First and third panel: $m$ against $m^{c}/m$, averaged over datasets and seeds. Color encodes the backbone, marker shape the setting, and lines join the settings of the same backbone. Second and fourth panel show the paired change $\Delta_{A\to B}$ of the retained fraction for each change of setting, between runs that share dataset and seed (mean $\pm$ standard error over the pairs).}
\label{fig:adaptation}
\end{figure*}

\input{Table_H1}

\Cref{fig:adaptation} compares the four settings on two quantities: the clean metric $m$, which measures how well a model performs, and the retained fraction $m^c/m$, which measures how much of this performance it keeps under corruption. For each run, the retained fraction is averaged over the full corruption grid. For each task, the left panel places each backbone and setting in this plane, and the right panel isolates the effect of each change of setting $A \to B$ with a paired comparison. For a given backbone, the runs of $A$ and $B$ trained on the same dataset with the same seed share the data split and the head  initialization, and we compute the difference of their retained fractions, $\Delta_{A\to B} = (m^c/m)_B - (m^c/m)_A$. Averaging this difference over the (dataset, seed) pairs removes the variability due to the data split, which is large on the smaller datasets. A positive $\Delta_{A\to B}$ means that $B$ keeps a larger share of its clean performance than $A$. The clean and corrupted metrics of every backbone and setting, averaged over the corruption grid, datasets and seeds, are reported in \Cref{tab:adaptation}. Three observations follow.
\paragraph{Clean performance and robustness.}
A small difference in clean performance can hide a large difference in robustness. \Cref{tab:adaptation} shows this for ResNet-34 in classification. With a frozen backbone, its clean accuracy is 4--6 percentage points below that of the two Transformers. With the last block fine-tuned, the gap is only 1--2 points. Under corruption, however, ResNet-34 retains only 0.71--0.79 of its accuracy, against 0.85--0.91 for the Transformers. Within ResNet-34, H+SN has the lowest clean accuracy of the four settings but the highest retained fraction. In segmentation, ResNet-34 is below the Transformers on both quantities. Its clean Dice is 25--35 points lower with a frozen backbone and 12--19 points lower with the last block fine-tuned. Its retained fraction is 0.61--0.63, against 0.71--0.81. With a frozen backbone, however, its clean Dice is only 0.32 on average, so its retained fraction in segmentation is not reliable.

\paragraph{Fine-tuning the last block.}
H $\to$ H+L improves the clean metric in both tasks. In classification, it also improves the retained fraction, with $\Delta_{\mathrm{H}\to\mathrm{H+L}}$ between $+0.04$ and $+0.06$ for all backbones. In segmentation, the retained fraction increases for DINOv2, from 0.76 to 0.81, and decreases slightly for ResNet-34 and ViT-B. The clean Dice, however, increases by 19--36 points, and the corrupted Dice by 13--22 points, for all backbones. All models with H+L therefore perform better under corruption, also when their retained fraction is lower.

\paragraph{Spectral penalty.}
On a frozen backbone, H $\to$ H+SN increases the retained fraction in classification for all backbones. The increase is 0.08 for ResNet-34 and 0.02--0.03 for the Transformers. For ResNet-34, the corrupted accuracy also increases by 5 points, from 0.61 to 0.66. For the Transformers, it changes by less than one point. In segmentation, the penalty changes the retained fraction by less than 0.01. With the last block fine-tuned, the penalty changes the retained fraction by less than 0.01 in both tasks.

%% file: Table_H1.tex
\begin{table}[pos=!htbp]
\centering
\footnotesize
\setlength{\tabcolsep}{3pt}
\caption{Clean metric $m$, corrupted metric $m^c$ and retained fraction $m^c/m$ for each backbone and fine-tuning setting. Accuracy in classification and Dice score in segmentation. The corrupted metric and the retained fraction are averaged over the corruption grid, and all values over datasets and five seeds.}
\label{tab:adaptation}
\begin{tabular*}{\columnwidth}{@{\extracolsep{\fill}}llcccccc@{}}
\toprule
 & & \multicolumn{3}{c}{\textbf{Classification}} & \multicolumn{3}{c}{\textbf{Segmentation}} \\
\cmidrule(lr){3-5} \cmidrule(lr){6-8}
\textbf{Backbone} & \textbf{Config.} & $m$ & $m^c$ & $m^c/m$ & $m$ & $m^c$ & $m^c/m$ \\
\midrule
 \multirow{4}{*}{ResNet-34} & H & 0.860 & 0.607 & 0.707 & 0.315 & 0.199 & 0.624 \\
  & H+SN & 0.839 & 0.660 & 0.787 & 0.311 & 0.199 & 0.630 \\
  & H+L & 0.924 & 0.689 & 0.748 & 0.670 & 0.417 & 0.610 \\
  & H+L+SN & 0.924 & 0.694 & 0.753 & 0.669 & 0.419 & 0.615 \\
\midrule
 \multirow{4}{*}{ViT-B/16} & H & 0.903 & 0.763 & 0.846 & 0.572 & 0.439 & 0.755 \\
  & H+SN & 0.880 & 0.767 & 0.872 & 0.561 & 0.429 & 0.753 \\
  & H+L & 0.934 & 0.838 & 0.896 & 0.789 & 0.573 & 0.719 \\
  & H+L+SN & 0.935 & 0.836 & 0.893 & 0.785 & 0.565 & 0.714 \\
\midrule
 \multirow{4}{*}{DINOv2} & H & 0.912 & 0.774 & 0.849 & 0.665 & 0.513 & 0.762 \\
  & H+SN & 0.901 & 0.782 & 0.868 & 0.662 & 0.511 & 0.763 \\
  & H+L & 0.944 & 0.860 & 0.911 & 0.858 & 0.695 & 0.807 \\
  & H+L+SN & 0.946 & 0.863 & 0.912 & 0.856 & 0.693 & 0.807 \\
\bottomrule
\end{tabular*}
\end{table}

%% file: I_qualitative.tex
\section{Qualitative examples for all backbones}
\label{app:qualitative}
\begin{figure*}[pos=!tp]
\centering
\includegraphics[width=\textwidth]{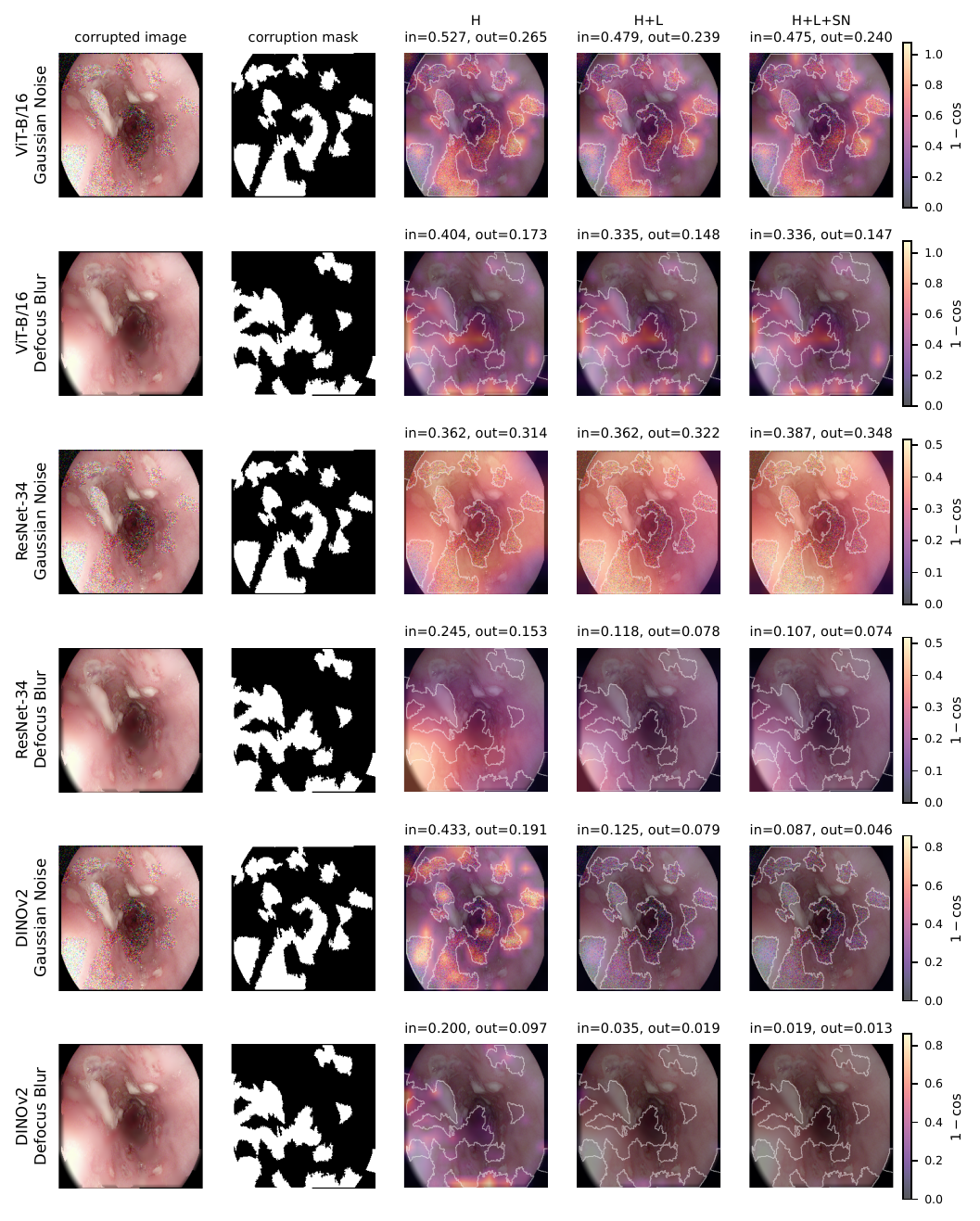}
\caption{Per-backbone version of \Cref{fig:qualitative}, on the same image and corruptions and with the same layout. Each backbone has its own color scale, shown on the right of its rows.}
\label{fig:qualitative_all}
\end{figure*}

\Cref{fig:qualitative_all} extends the example of \Cref{sec:res_qualitative} to the three backbones, on the same image, mask and corruptions. Since the range of the distortion differs across backbones, each backbone has its own color scale, and the mean values above the panels should be used to compare them.

In every row, the distortion is visible also outside the corrupted region. The spatial pattern depends on the backbone. For ResNet-34, the distortion map is smooth and covers most of the image, since each location of its coarse $7 \times 7$ grid has a large footprint. Under Gaussian noise, the distortion outside the corrupted region is almost as large as inside it (0.314 against 0.362 with H). This agrees with the larger leakage ratio of ResNet-34 at the head input (\Cref{sec:res_propagation}). For ViT-B, the distortion is concentrated in a few tokens, both inside and outside the corrupted region.

Fine-tuning the last block reduces the distortion for all backbones, but less for ViT-B and ResNet-34 than for DINOv2. Under defocus blur, for example, the inside distortion decreases by 17\% for ViT-B, by 52\% for ResNet-34 and by 82\% for DINOv2. The only exception is ResNet-34 under Gaussian noise, whose inside distortion does not decrease on this image (0.362 for both H and H+L). On average over the classification sweep, fine-tuning the last block also reduces the distortion of ResNet-34 (\Cref{fig:dose_cls}). The smaller drift of DINOv2 with the last block fine-tuned is consistent with \Cref{sec:res_guarantees}, where the bound is most informative for this backbone. Adding the spectral penalty changes the maps little for ViT-B and ResNet-34, and further reduces the distortion of DINOv2, for instance from 0.125 to 0.087 inside the corrupted region under Gaussian noise.

%% file: J_per_dataset.tex
\section{Per-dataset results}
\label{app:per_dataset}

The figures in the body average over the datasets of each task. \Cref{tab:claims_per_dataset} checks the main results on each dataset separately, averaged over the three backbones. Scattered masks cause more damage than encircling masks on every dataset, with a median ratio of 1.4--2.5 in classification and 1.9--3.3 in segmentation, and the smallest effect on Kvasir-Capsule. At $r = 0.3$, the outside drift is the better predictor of the damage for 95--98\% of the classification models and, on the images whose lesion is not corrupted, for 72--83\% of the segmentation models. Under the global Gaussian noise of \Cref{app:certificate_global}, the certified drop of H+L+SN stays below 0.22 and the observed drop below 0.015 on every dataset. The largest certified drops are on CVC-ColonDB and ETIS-Larib, the two datasets with the lowest clean Dice.

\input{Table_J1}

%% file: Table_J1.tex
\begin{table}[pos=!htbp]
\centering
\footnotesize
\setlength{\tabcolsep}{3pt}
\caption{Main quantities for each dataset, averaged over the three backbones. \emph{Scat./enc.} is the median ratio of scattered to encircling damage at $r \leq 0.6$, as in \Cref{sec:res_placement}. \emph{Out better} is the share of trained models for which the outside drift is the better predictor of the damage at $r = 0.3$, as in \Cref{fig:predicts}. In segmentation, it uses only the images whose lesion is not corrupted. \emph{Cert.} and \emph{Obs.} are the certified and observed drops of H+L+SN under the global Gaussian noise of \Cref{app:certificate_global}.}
\label{tab:claims_per_dataset}
\begin{tabular*}{\columnwidth}{@{\extracolsep{\fill}}lrrrr@{}}
\toprule
Dataset & Scat./enc. & Out better & Cert. & Obs. \\
\midrule
\multicolumn{5}{@{}l}{\textbf{Classification}} \\
\hspace{1.2em}Kvasir-v2      & 2.52 & 0.95 & 0.086 & 0.009 \\
\hspace{1.2em}Hyper-Kvasir   & 1.53 & 0.98 & 0.057 & 0.007 \\
\hspace{1.2em}Kvasir-Capsule & 1.39 & 0.97 & 0.009 & 0.003 \\
\addlinespace[3pt]
\multicolumn{5}{@{}l}{\textbf{Segmentation}} \\
\hspace{1.2em}Kvasir-SEG     & 2.58 & 0.82 & 0.096 & 0.002 \\
\hspace{1.2em}CVC-ClinicDB   & 3.32 & 0.72 & 0.163 & 0.004 \\
\hspace{1.2em}CVC-ColonDB    & 2.30 & 0.72 & 0.212 & 0.013 \\
\hspace{1.2em}ETIS-Larib     & 1.86 & 0.73 & 0.165 & 0.014 \\
\hspace{1.2em}AIRCARE        & 2.43 & 0.83 & 0.121 & 0.004 \\
\bottomrule
\end{tabular*}
\end{table}

%% file: cas-refs.bib
@inproceedings{szegedy2014intriguing,
  author    = {Szegedy, Christian and Zaremba, Wojciech and Sutskever, Ilya and Bruna, Joan and Erhan, Dumitru and Goodfellow, Ian and Fergus, Rob},
  title     = {Intriguing properties of neural networks},
  booktitle = {International Conference on Learning Representations},
  year      = {2014}
}

@inproceedings{goodfellow2015explaining,
  author    = {Goodfellow, Ian J. and Shlens, Jonathon and Szegedy, Christian},
  title     = {Explaining and Harnessing Adversarial Examples},
  booktitle = {International Conference on Learning Representations},
  year      = {2015}
}

@inproceedings{madry2018towards,
  author    = {Madry, Aleksander and Makelov, Aleksandar and Schmidt, Ludwig and Tsipras, Dimitris and Vladu, Adrian},
  title     = {Towards Deep Learning Models Resistant to Adversarial Attacks},
  booktitle = {International Conference on Learning Representations},
  year      = {2018}
}

@article{nazir2024recent,
  author    = {Nazir, Nahida and Sarwar, Abid and Saini, Baljit Singh},
  title     = {Recent developments in denoising medical images using deep learning: An overview of models, techniques, and challenges},
  journal   = {Micron},
  volume    = {180},
  pages     = {103615},
  year      = {2024},
  doi       = {10.1016/j.micron.2024.103615}
}

@inproceedings{jimenez2025picture,
  author    = {Jim{\'e}nez-S{\'a}nchez, Amelia and Avlona, Natalia-Rozalia and De Boer, Sarah and Campello, V{\'\i}ctor M and Feragen, Aasa and Ferrante, Enzo and Ganz, Melanie and Gichoya, Judy Wawira and Gonzalez, Camila and Groefsema, Steff and others},
  title     = {In the picture: Medical imaging datasets, artifacts, and their living review},
  booktitle = {ACM Conference on Fairness, Accountability, and Transparency},
  pages     = {511--531},
  year      = {2025}, 
  doi = {10.1145/3715275.3732035}
}

@article{rodrigues2025objective,
  author    = {Rodrigues, Rafael and L{\'e}v{\^e}que, Lucie and Guti{\'e}rrez, Jes{\'u}s and Jebbari, Houda and Outtas, Meriem and Zhang, Lu and Chetouani, Aladine and Al-Juboori, Shaymaa and Martini, Maria G and Pinheiro, Antonio MG},
  title     = {Objective quality assessment of medical images and videos: review and challenges},
  journal   = {Multimedia Tools and Applications},
  volume    = {84},
  number    = {25},
  pages     = {29915--29948},
  year      = {2025},
  doi       = {10.1007/s11042-024-20292-x}
}

@inproceedings{hendrycks2019benchmarking,
  author    = {Hendrycks, Dan and Dietterich, Thomas},
  title     = {Benchmarking Neural Network Robustness to Common Corruptions and Perturbations},
  booktitle = {International Conference on Learning Representations},
  year      = {2019}
}

@inproceedings{bhojanapalli2021understanding,
  author    = {Bhojanapalli, Srinadh and Chakrabarti, Ayan and Glasner, Daniel and Li, Daliang and Unterthiner, Thomas and Veit, Andreas},
  title     = {Understanding robustness of transformers for image classification},
  booktitle = {IEEE/CVF International Conference on Computer Vision},
  pages     = {10211--10221},
  year      = {2021},
  doi       = {10.1109/iccv48922.2021.01007}
}

@inproceedings{schneider2020improving,
  author    = {Schneider, Steffen and Rusak, Evgenia and Eck, Luisa and Bringmann, Oliver and Brendel, Wieland and Bethge, Matthias},
  title     = {Improving robustness against common corruptions by covariate shift adaptation},
  booktitle = {Advances in Neural Information Processing Systems},
  pages     = {11539--11551},
  year      = {2020}
}

@inproceedings{rusak2020simple,
  author    = {Rusak, Evgenia and Schott, Lukas and Zimmermann, Roland S and Bitterwolf, Julian and Bringmann, Oliver and Bethge, Matthias and Brendel, Wieland},
  title     = {A simple way to make neural networks robust against diverse image corruptions},
  booktitle = {European Conference on Computer Vision},
  pages     = {53--69},
  year      = {2020},
  doi       = {10.1007/978-3-030-58580-8_4}
}

@inproceedings{zhang2022benchmarking,
  author    = {Zhang, Yunlong and Sun, Yuxuan and Li, Honglin and Zheng, Sunyi and Zhu, Chenglu and Yang, Lin},
  title     = {Benchmarking the Robustness of Deep Neural Networks to Common Corruptions in Digital Pathology},
  booktitle = {Medical Image Computing and Computer Assisted Intervention},
  pages     = {242--252},
  year      = {2022},
  doi       = {10.1007/978-3-031-16434-7_24}
}

@article{Boone2023ROODMRI,
  author    = {Lyndon Boone and Mahdi Biparva and Parisa {Mojiri Forooshani} and Joel Ramirez and Mario Masellis and Robert Bartha and Sean Symons and Stephen Strother and Sandra E. Black and Chris Heyn and Anne L. Martel and Richard H. Swartz and Maged Goubran},
  title     = {{ROOD-MRI}: Benchmarking the robustness of deep learning segmentation models to out-of-distribution and corrupted data in {MRI}},
  journal   = {NeuroImage},
  volume    = {278},
  pages     = {120289},
  year      = {2023},
  doi       = {10.1016/j.neuroimage.2023.120289}
}

@inproceedings{Imam2025ontherobustness,
  author    = {Imam, Raza and Marew, Rufael and Yaqub, Mohammad},
  title     = {On the Robustness of Medical Vision-Language Models: Are They Truly Generalizable?},
  booktitle = {Medical Image Understanding and Analysis},
  pages     = {233--256},
  year      = {2026},
  doi       = {10.1007/978-3-031-98688-8_17}
}

@article{brown2017adversarial,
  author    = {Brown, Tom B and Man{\'e}, Dandelion and Roy, Aurko and Abadi, Mart{\'\i}n and Gilmer, Justin},
  title     = {Adversarial patch},
  journal   = {arXiv preprint arXiv:1712.09665},
  year      = {2017}
}

@inproceedings{rossolini2024attentionbased,
  author    = {Rossolini, Giulio and Biondi, Alessandro and Buttazzo, Giorgio},
  title     = {Attention-Based Real-Time Defenses for Physical Adversarial Attacks in Vision Applications},
  booktitle = {ACM/IEEE International Conference on Cyber-Physical Systems},
  pages     = {23--32},
  year      = {2024},
  doi       = {10.1109/iccps61052.2024.00009}
}

@inproceedings{hu2021naturalistic,
  author={Hu, Yu-Chih-Tuan and Chen, Jun-Cheng and Kung, Bo-Han and Hua, Kai-Lung and Tan, Daniel Stanley},
  title     = {Naturalistic physical adversarial patch for object detectors},
  booktitle = {IEEE/CVF International Conference on Computer Vision},
  pages     = {7828--7837},
  year      = {2021},
  doi       = {10.1109/iccv48922.2021.00775}
}

@article{ali2021framework,
  author    = {Sharib Ali and Felix Zhou and Adam Bailey and Barbara Braden and James E. East and Xin Lu and Jens Rittscher},
  title     = {A deep learning framework for quality assessment and restoration in video endoscopy},
  journal   = {Medical Image Analysis},
  volume    = {68},
  pages     = {101900},
  year      = {2021},
  doi       = {10.1016/j.media.2020.101900}
}

@inproceedings{ilyas2019adversarial,
  author    = {Ilyas, Andrew and Santurkar, Shibani and Tsipras, Dimitris and Engstrom, Logan and Tran, Brandon and Madry, Aleksander},
  title     = {Adversarial examples are not bugs, they are features},
  booktitle = {Advances in Neural Information Processing Systems},
  pages     = {125--136},
  year      = {2019}
}

@article{engstrom2019adversarial,
  author    = {Engstrom, Logan and Ilyas, Andrew and Santurkar, Shibani and Tsipras, Dimitris and Tran, Brandon and Madry, Aleksander},
  title     = {Adversarial robustness as a prior for learned representations},
  journal   = {arXiv preprint arXiv:1906.00945},
  year      = {2019}
}

@inproceedings{caron2021emerging,
  author    = {Caron, Mathilde and Touvron, Hugo and Misra, Ishan and J{\'e}gou, Herv{\'e} and Mairal, Julien and Bojanowski, Piotr and Joulin, Armand},
  title     = {Emerging properties in self-supervised vision transformers},
  booktitle = {IEEE/CVF International Conference on Computer Vision},
  pages     = {9630--9640},
  year      = {2021},
  doi       = {10.1109/iccv48922.2021.00951}
}

@inproceedings{he2022masked,
  author    = {He, Kaiming and Chen, Xinlei and Xie, Saining and Li, Yanghao and Doll{\'a}r, Piotr and Girshick, Ross},
  title     = {Masked autoencoders are scalable vision learners},
  booktitle = {IEEE/CVF Conference on Computer Vision and Pattern Recognition},
  pages     = {15979--15988},
  year      = {2022},
  doi       = {10.1109/cvpr52688.2022.01553}
}

@article{ericsson2022self,
  author    = {Ericsson, Linus and Gouk, Henry and Loy, Chen Change and Hospedales, Timothy M},
  title     = {Self-supervised representation learning: Introduction, advances, and challenges},
  journal   = {IEEE Signal Processing Magazine},
  volume    = {39},
  number    = {3},
  pages     = {42--62},
  year      = {2022},
  doi       = {10.1109/msp.2021.3134634}
}

@article{juodelyte2023revisiting,
  title={Revisiting hidden representations in transfer learning for medical imaging},
  author={Juodelyte, Dovile and Jim{\'e}nez-S{\'a}nchez, Amelia and Cheplygina, Veronika},
  journal={arXiv preprint arXiv:2302.08272},
  year={2023}
}

@inproceedings{juodelyte2024source,
  author    = {Juodelyte, Dovile and Lu, Yucheng and Jim{\'e}nez-S{\'a}nchez, Amelia and Bottazzi, Sabrina and Ferrante, Enzo and Cheplygina, Veronika},
  title     = {Source matters: Source dataset impact on model robustness in medical imaging},
  booktitle = {Applications of Medical Artificial Intelligence},
  pages     = {105--115},
  year      = {2025},
  doi       = {10.1007/978-3-031-82007-6_11}
}

@inproceedings{he2016deep,
  author    = {He, Kaiming and Zhang, Xiangyu and Ren, Shaoqing and Sun, Jian},
  title     = {Deep residual learning for image recognition},
  booktitle = {IEEE Conference on Computer Vision and Pattern Recognition},
  pages     = {770--778},
  year      = {2016},
  doi       = {10.1109/cvpr.2016.90}
}

@inproceedings{dosovitskiy2021an,
  author    = {Alexey Dosovitskiy and Lucas Beyer and Alexander Kolesnikov and Dirk Weissenborn and Xiaohua Zhai and Thomas Unterthiner and Mostafa Dehghani and Matthias Minderer and Georg Heigold and Sylvain Gelly and Jakob Uszkoreit and Neil Houlsby},
  title     = {An Image is Worth 16x16 Words: Transformers for Image Recognition at Scale},
  booktitle = {International Conference on Learning Representations},
  year      = {2021}
}

@article{oquab2024dinov,
  author    = {Maxime Oquab and Timoth{\'e}e Darcet and Th{\'e}o Moutakanni and Huy V. Vo and Marc Szafraniec and Vasil Khalidov and Pierre Fernandez and Daniel Haziza and Francisco Massa and Alaaeldin El-Nouby and Mido Assran and Nicolas Ballas and Wojciech Galuba and Russell Howes and Po-Yao Huang and Shang-Wen Li and Ishan Misra and Michael Rabbat and Vasu Sharma and Gabriel Synnaeve and Hu Xu and Herv{\'e} J{\'e}gou and Julien Mairal and Patrick Labatut and Armand Joulin and Piotr Bojanowski},
  title     = {{DINOv2}: Learning Robust Visual Features without Supervision},
  journal   = {Transactions on Machine Learning Research},
  year      = {2024}
}

@inproceedings{pogorelov2017kvasir,
  author    = {Pogorelov, Konstantin and Randel, Kristin Ranheim and Griwodz, Carsten and Eskeland, Sigrun Losada and de Lange, Thomas and Johansen, Dag and Spampinato, Concetto and Dang-Nguyen, Duc-Tien and Lux, Mathias and Schmidt, Peter Thelin and others},
  title     = {{Kvasir}: A multi-class image dataset for computer aided gastrointestinal disease detection},
  booktitle = {ACM Multimedia Systems Conference},
  pages     = {164--169},
  year      = {2017},
  doi       = {10.1145/3083187.3083212}
}

@article{zhou2021review,
  author    = {Zhou, S Kevin and Greenspan, Hayit and Davatzikos, Christos and Duncan, James S and Van Ginneken, Bram and Madabhushi, Anant and Prince, Jerry L and Rueckert, Daniel and Summers, Ronald M},
  title     = {A review of deep learning in medical imaging: Imaging traits, technology trends, case studies with progress highlights, and future promises},
  journal   = {Proceedings of the IEEE},
  volume    = {109},
  number    = {5},
  pages     = {820--838},
  year      = {2021},
  doi       = {10.1109/jproc.2021.3054390}
}

@inproceedings{brau2023robust,
  author    = {Brau, Fabio and Rossolini, Giulio and Biondi, Alessandro and Buttazzo, Giorgio},
  title     = {Robust-by-design classification via unitary-gradient neural networks},
  booktitle = {AAAI Conference on Artificial Intelligence},
  pages     = {14729--14737},
  year      = {2023},
  doi       = {10.1609/aaai.v37i12.26721}
}

@article{ma2024segment,
  author    = {Ma, Jun and He, Yuting and Li, Feifei and Han, Lin and You, Chenyu and Wang, Bo},
  title     = {Segment anything in medical images},
  journal   = {Nature Communications},
  volume    = {15},
  number    = {1},
  pages     = {654},
  year      = {2024},
  doi       = {10.1038/s41467-024-44824-z}
}

@article{ma2024u,
  author    = {Ma, Jun and Li, Feifei and Wang, Bo},
  title     = {{U-Mamba}: Enhancing long-range dependency for biomedical image segmentation},
  journal   = {arXiv preprint arXiv:2401.04722},
  year      = {2024}
}

@article{kushol2023effects,
  author    = {Kushol, Rafsanjany and Parnianpour, Pedram and Wilman, Alan H and Kalra, Sanjay and Yang, Yee-Hong},
  title     = {Effects of {MRI} scanner manufacturers in classification tasks with deep learning models},
  journal   = {Scientific Reports},
  volume    = {13},
  number    = {1},
  pages     = {16791},
  year      = {2023},
  doi       = {10.1038/s41598-023-43715-5}
}

@article{melazzini2025ai,
  author    = {Melazzini, Luca and Bortolotto, Chandra and Brizzi, Leonardo and Achilli, Marina and Basla, Nicoletta and D'Onorio De Meo, Alessandro and Gerbasi, Alessia and Bottinelli, Olivia Maria and Bellazzi, Riccardo and Preda, Lorenzo},
  title     = {{AI} for image quality and patient safety in {CT} and {MRI}},
  journal   = {European Radiology Experimental},
  volume    = {9},
  number    = {1},
  pages     = {28},
  year      = {2025},
  doi       = {10.1186/s41747-025-00562-5}
}

@article{di2024medmnist,
  title={{MedMNIST-C}: Comprehensive benchmark and improved classifier robustness by simulating realistic image corruptions},
  author={Di Salvo, Francesco and Doerrich, Sebastian and Ledig, Christian},
  journal={arXiv preprint arXiv:2406.17536},
  year={2024}
}

@article{jaspers2024robustness,
  author    = {Jaspers, Tim JM and Boers, Tim GW and Kusters, Carolus HJ and Jong, Martijn R and Jukema, Jelmer B and de Groof, Albert J and Bergman, Jacques J and de With, Peter HN and van der Sommen, Fons},
  title     = {Robustness evaluation of deep neural networks for endoscopic image analysis: Insights and strategies},
  journal   = {Medical Image Analysis},
  volume    = {94},
  pages     = {103157},
  year      = {2024},
  doi       = {10.1016/j.media.2024.103157}
}

@article{marchiori2026benchmarking,
  author    = {Marchiori Pietrosanti, Giulia and Rossolini, Giulio and Biondi, Alessandro and Buttazzo, Giorgio},
  title     = {Benchmarking the spatial robustness of {DNNs} via natural and adversarial localized corruptions},
  journal   = {Pattern Recognition},
  volume    = {172},
  pages     = {112412},
  year      = {2026},
  doi       = {10.1016/j.patcog.2025.112412}
}

@inproceedings{raghu2021dovision,
  author    = {Raghu, Maithra and Unterthiner, Thomas and Kornblith, Simon and Zhang, Chiyuan and Dosovitskiy, Alexey},
  title     = {Do Vision Transformers See Like Convolutional Neural Networks?},
  booktitle = {Advances in Neural Information Processing Systems},
  pages     = {12116--12128},
  year      = {2021}
}

@inproceedings{luo2016understanding,
  author    = {Luo, Wenjie and Li, Yujia and Urtasun, Raquel and Zemel, Richard},
  title     = {Understanding the effective receptive field in deep convolutional neural networks},
  booktitle = {Advances in Neural Information Processing Systems},
  year      = {2016}
}

@inproceedings{gu2022vision,
  author    = {Gu, Jindong and Tresp, Volker and Qin, Yao},
  title     = {Are vision transformers robust to patch perturbations?},
  booktitle = {European Conference on Computer Vision},
  pages     = {404--421},
  year      = {2022},
  doi       = {10.1007/978-3-031-19775-8_24}
}

@article{borgli2020hyperkvasir,
  author    = {Borgli, Hanna and Thambawita, Vajira and Smedsrud, Pia H and Hicks, Steven and Jha, Debesh and Eskeland, Sigrun L and Randel, Kristin Ranheim and Pogorelov, Konstantin and Lux, Mathias and Nguyen, Duc Tien Dang and Johansen, Dag and Griwodz, Carsten and Stensland, H{\aa}kon K and Garcia-Ceja, Enrique and Schmidt, Peter T and Hammer, Hugo L and Riegler, Michael A and Halvorsen, P{\aa}l and de Lange, Thomas},
  title     = {{HyperKvasir}, a comprehensive multi-class image and video dataset for gastrointestinal endoscopy},
  journal   = {Scientific Data},
  volume    = {7},
  number    = {1},
  pages     = {283},
  year      = {2020},
  doi       = {10.1038/s41597-020-00622-y}
}

@article{smedsrud2021kvasircapsule,
  author    = {Smedsrud, Pia H and Thambawita, Vajira and Hicks, Steven A and Gjestang, Henrik and Nedrejord, Oda Olsen and N{\ae}ss, Espen and Borgli, Hanna and Jha, Debesh and Berstad, Tor Jan Derek and Eskeland, Sigrun L and others},
  title     = {{Kvasir-Capsule}, a video capsule endoscopy dataset},
  journal   = {Scientific Data},
  volume    = {8},
  number    = {1},
  pages     = {142},
  year      = {2021}, 
  doi       = {10.1038/s41597-021-00920-z}
}

@inproceedings{jha2020kvasirseg,
  author    = {Jha, Debesh and Smedsrud, Pia H. and Riegler, Michael A. and Halvorsen, P{\aa}l and de Lange, Thomas and Johansen, Dag and Johansen, H{\aa}vard D.},
  title     = {{Kvasir-SEG}: A Segmented Polyp Dataset},
  booktitle = {International Conference on MultiMedia Modeling},
  pages     = {451--462},
  year      = {2020},
  doi       = {10.1007/978-3-030-37734-2_37}
}

@article{bernal2015wm,
  author    = {Bernal, Jorge and S{\'a}nchez, F. Javier and Fern{\'a}ndez-Esparrach, Gloria and Gil, Debora and Rodr{\'i}guez, Cristina and Vilari{\~n}o, Fernando},
  title     = {{WM-DOVA} maps for accurate polyp highlighting in colonoscopy: Validation vs. saliency maps from physicians},
  journal   = {Computerized Medical Imaging and Graphics},
  volume    = {43},
  pages     = {99--111},
  year      = {2015},
  doi       = {10.1016/j.compmedimag.2015.02.007}
}

@article{bernal2012towards,
  author    = {Bernal, Jorge and S{\'a}nchez, F. Javier and Vilari{\~n}o, Fernando},
  title     = {Towards automatic polyp detection with a polyp appearance model},
  journal   = {Pattern Recognition},
  volume    = {45},
  number    = {9},
  pages     = {3166--3182},
  year      = {2012},
  doi       = {10.1016/j.patcog.2012.03.002}
}

@article{silva2014toward,
  author    = {Silva, Juan and Histace, Aymeric and Romain, Olivier and Dray, Xavier and Granado, Bertrand},
  title     = {Toward embedded detection of polyps in {WCE} images for early diagnosis of colorectal cancer},
  journal   = {International Journal of Computer Assisted Radiology and Surgery},
  volume    = {9},
  number    = {2},
  pages     = {283--293},
  year      = {2014},
  doi       = {10.1007/s11548-013-0926-3}
}

@inproceedings{miyato2018spectral,
  author    = {Miyato, Takeru and Kataoka, Toshiki and Koyama, Masanori and Yoshida, Yuichi},
  title     = {Spectral Normalization for Generative Adversarial Networks},
  booktitle = {International Conference on Learning Representations},
  year      = {2018}
}

@inproceedings{cisse2017parseval,
  author    = {Cisse, Moustapha and Bojanowski, Piotr and Grave, Edouard and Dauphin, Yann and Usunier, Nicolas},
  title     = {{Parseval} Networks: Improving Robustness to Adversarial Examples},
  booktitle = {International Conference on Machine Learning},
  pages     = {854--863},
  year      = {2017}
}

@inproceedings{tsuzuku2018lipschitz,
  author    = {Tsuzuku, Yusuke and Sato, Issei and Sugiyama, Masashi},
  title     = {{Lipschitz}-Margin Training: Scalable Certification of Perturbation Invariance for Deep Neural Networks},
  booktitle = {Advances in Neural Information Processing Systems},
  year      = {2018}
}

@inproceedings{cohen2019certified,
  author    = {Cohen, Jeremy and Rosenfeld, Elan and Kolter, Zico},
  title     = {Certified Adversarial Robustness via Randomized Smoothing},
  booktitle = {International Conference on Machine Learning},
  pages     = {1310--1320},
  year      = {2019}
}

@inproceedings{fischer2021scalable,
  author    = {Fischer, Marc and Baader, Maximilian and Vechev, Martin},
  title     = {Scalable Certified Segmentation via Randomized Smoothing},
  booktitle = {International Conference on Machine Learning},
  pages     = {3340--3351},
  year      = {2021}
}

@inproceedings{laousy2023towards,
  author    = {Laousy, Othmane and Araujo, Alexandre and Chassagnon, Guillaume and Paragios, Nikos and Revel, Marie-Pierre and Vakalopoulou, Maria},
  title     = {Certification of Deep Learning Models for Medical Image Segmentation},
  booktitle = {Medical Image Computing and Computer Assisted Intervention},
  pages     = {611--621},
  year      = {2023},
  doi       = {10.1007/978-3-031-43901-8_58}
}

@inproceedings{li2021tss,
  author    = {Li, Linyi and Weber, Maurice and Xu, Xiaojun and Rimanic, Luka and Kailkhura, Bhavya and Xie, Tao and Zhang, Ce and Li, Bo},
  title     = {{TSS}: Transformation-Specific Smoothing for Robustness Certification},
  booktitle = {ACM SIGSAC Conference on Computer and Communications Security},
  pages     = {535--557},
  year      = {2021},
  doi       = {10.1145/3460120.3485258}
}
